\documentclass[10pt,twocolumn,letterpaper]{article}

\usepackage[pagenumbers]{cvpr}

\newenvironment{takeaway}[1]
  {\begin{quote}\textbf{#1.}\itshape}
  {\end{quote}}

\usepackage{multirow}
\usepackage{xcolor}
\usepackage{booktabs}
\usepackage{array}
\usepackage{colortbl}

\definecolor{deltablue}{HTML}{F0F5FA}
\definecolor{fullblue}{HTML}{EAF2FA}
\definecolor{ablorange}{HTML}{FFF3E8}

\definecolor{cvprblue}{rgb}{0.21,0.49,0.74}
\usepackage[pagebackref,breaklinks,colorlinks,allcolors=cvprblue]{hyperref}

\title{Learning from Fusion Failures: Reversal-Aware Optimization\\
to Mitigate Overconfidence in Medical LVLMs}
\author{
	Siqi Wang$^{1}$ \quad
	Lehan Wang$^{1}$ \quad
	Hualiang Wang$^{1}$ \quad
	Zhuangzhuang Chen$^{1}$ \\
	Zhengyu Chen$^{2}$ \quad
	Xiaomeng Li$^{1}$\thanks{Corresponding author.} \\
	[6pt]
	$^{1}$The Hong Kong University of Science and Technology \\
	$^{2}$Meituan
}

\begin{document}
\maketitle

\begin{abstract}
Reliable deployment of medical Large Vision-Language Models (LVLMs) requires both accurate predictions and trustworthy confidence estimates. However, neither visual information nor standard post-training necessarily improves predictive reliability. We identify two fusion failures: report dominance, where visual information provides limited accuracy gains, and fusion-associated overconfidence, where multimodal predictions overturn correct report-only predictions with high confidence. Moreover, post-training can amplify confidence in incorrect predictions despite improving accuracy. To mitigate these issues, we propose a confidence- and fusion-aware training objective that explicitly uses harmful multimodal prediction reversals to guide overconfidence suppression. Experiments on four medical VQA benchmarks spanning closed- and open-ended tasks demonstrate that these reliability issues are not inevitable and can be mitigated through reversal-aware post-training.
\end{abstract}

\section{Introduction}

In clinical settings, overconfident errors refer to incorrect predictions made with high confidence, which may discourage verification and increase the risk of inappropriate decisions. Reliable medical AI requires confidence estimates that differentiate between correct and incorrect predictions. This concern is particularly relevant to medical large vision-language models (LVLMs)~\citep{chen2024huatuogpt,sellergren2025medgemma,xu2025lingshu}, despite their strong benchmark performance~\citep{qin2024enhancing,omar2024benchmarking}. However, predictive accuracy alone does not guarantee reliable confidence estimation~\citep{Banerji2023ClinicalAIUncertainty}, and post-training may improve accuracy without corresponding gains in confidence calibration~\citep{leng2025taming,wang2026calibration}.

\begin{figure*}[!t]
  \centering
  \includegraphics[width=0.9\linewidth]{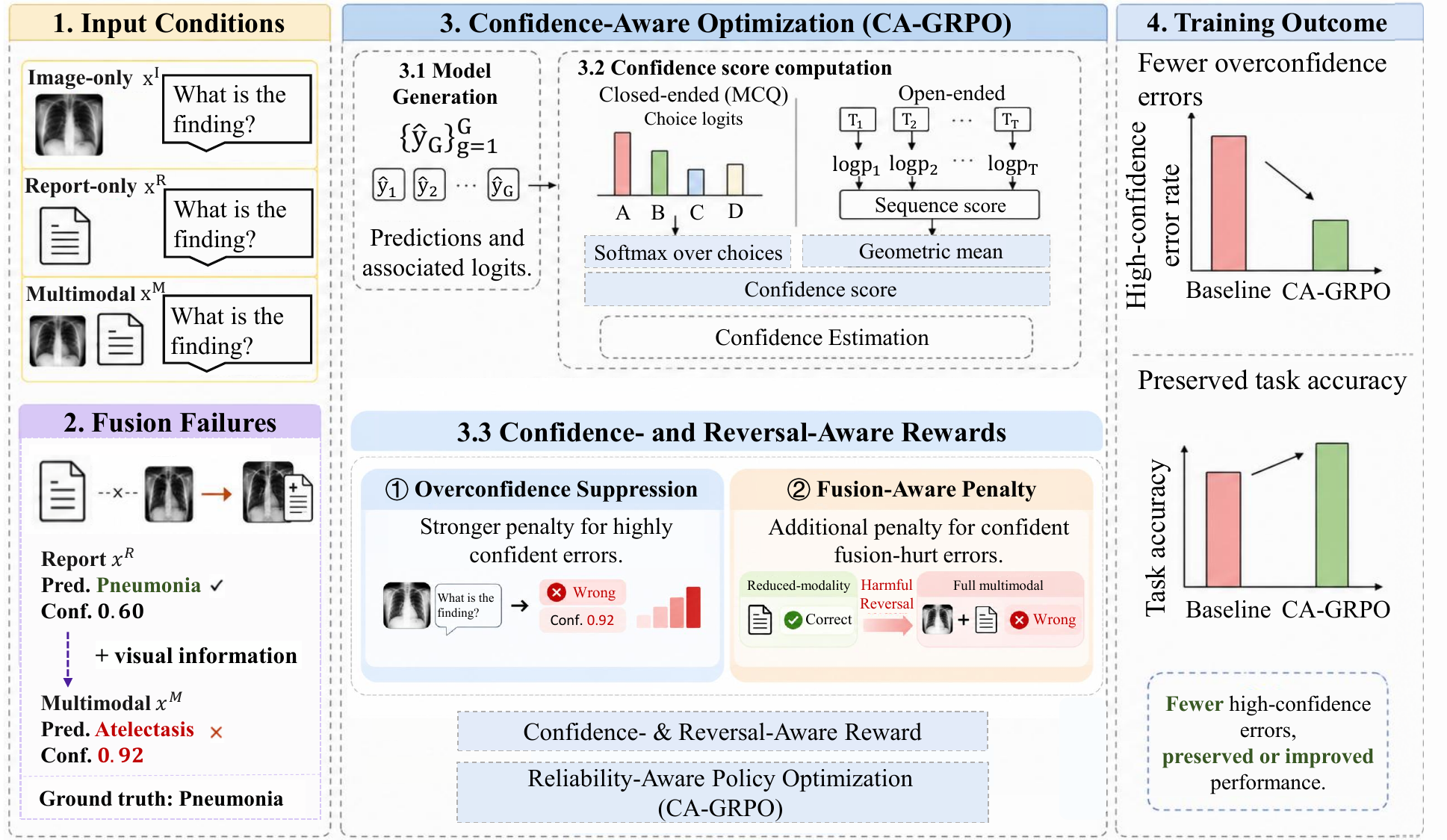}
    \caption{
        Overview of Fusion Failures and Confidence-Aware Group Relative Policy Optimization (CA-GRPO). CA-GRPO reduces overconfidence errors through confidence-aware and fusion-hurt rewards while preserving task performance.
    }
  \label{fig:main}
\end{figure*}

Unlike text-only models, medical LVLMs must integrate visual evidence with textual clinical information, introducing additional challenges for prediction reliability. Prior studies have highlighted that medical LVLMs often rely heavily on textual information, with visual evidence providing limited or even negative gains when text is sufficiently informative~\citep{buckley2026multimodal}. However, it remains unclear how modality fusion and post-training affect the way these models utilize visual information and shape their prediction confidence distributions~\citep{wang2020makes,li2026mllms,wang2026compose,Banerji2023ClinicalAIUncertainty}. To investigate this problem, we use MedThinkVQA~\citep{yao2026medical} as the primary diagnostic testbed, evaluating image-only, report-only, and multimodal predictions across post-training stages. We identify two fusion-related reliability issues. First, \textbf{report dominance}: visual evidence provides limited additional accuracy gains beyond textual reports. Second, \textbf{fusion-associated overconfidence}: multimodal fusion can overturn correct report-only predictions, resulting in high-confidence errors. Furthermore, standard post-training can amplify confidence in incorrect predictions despite improving accuracy. Together, these findings suggest that \textbf{\textit{neither adding visual evidence nor improving accuracy through post-training guarantees reliable multimodal predictions}}. Our empirical analysis reveals that adding visual evidence yields modest or even negative overall accuracy changes, typically within 3 percentage points relative to report-only predictions in the evaluated settings. Meanwhile, in some post-training settings, approximately 70\% of incorrect predictions receive confidence scores above 0.9, despite improvements in accuracy. We further examine how modality reliance varies across clinical reasoning categories (Supplementary Sec.~1).

These findings motivate post-training objectives that jointly address overconfident errors and harmful multimodal prediction reversals. However, existing calibration approaches address related but distinct objectives, such as post-hoc logit adjustment~\citep{guo2017calibration}, inference-time uncertainty estimation~\citep{eisenschlos2024selectively,xuan2025seeing,lyu2025calibrating}, and training-time confidence optimization in text-only and multimodal models~\citep{xu2024sayself,wang2026calibration,xiao2026vl,he2025mmboundary}. Moreover, expected calibration error (ECE) measures average calibration error but does not directly assess how well confidence distinguishes correct from incorrect predictions~\citep{ICLR2026_5393eaf0}. Although prior work has explored modality-aware optimization~\citep{ma2023calibrating,leng2024mitigating,Liu_2025_CVPR,ICLR2026_615675cc,ICLR2026_5393eaf0}, these approaches neither explicitly examine the relationship between logit-derived and self-reported confidence nor use logit-derived scores to penalize overconfident errors arising from harmful correctness reversals between reduced-modality and multimodal predictions during post-training.

To address this gap, we propose Confidence-Aware Group Relative Policy Optimization (CA-GRPO), which incorporates cross-condition correctness signals into confidence-aware training. Specifically, CA-GRPO combines an error-conditioned overconfidence penalty with a fusion-aware penalty targeting fusion-hurt errors, where a reduced-modality prediction is correct but the full multimodal prediction is incorrect.  As shown in Figure~\ref{fig:main}, both penalties use logits-derived score to discourage confident errors, with additional emphasis on harmful multimodal prediction reversals. We further observe that better logits-derived separation between correct and incorrect predictions is associated with more discriminative self-reported confidence.

This work makes three contributions:
\begin{itemize}
    \item We identify report dominance and fusion-associated overconfidence in medical LVLMs, and show that visual information and post-training do not guarantee more reliable multimodal inference, potentially amplifying confidence in incorrect predictions.

    \item We show that reliability failures can be mitigated through post-training. We introduce a confidence- and fusion-aware post-training framework that mitigates overconfidence and explicitly penalizes harmful reversals between reduced-modality and multimodal predictions.

    \item We observe a positive correlation between logits-derived and self-reported confidence separation for correct and incorrect predictions, supporting logits-guided reliability optimization.
\end{itemize}

\begin{figure*}[h]
    \centering
    \includegraphics[width=0.9\linewidth]{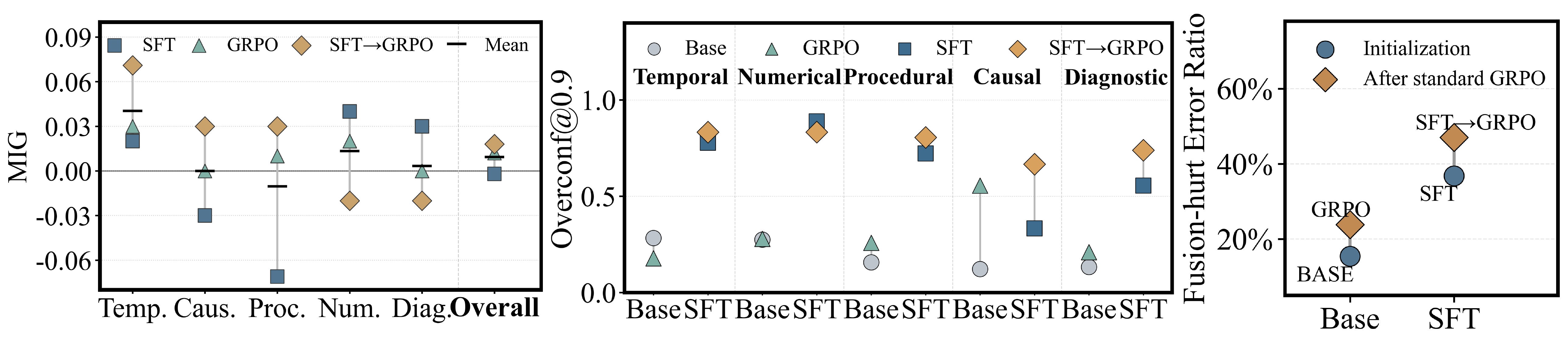}

    \caption{
        \textbf{Effects of visual evidence and post-training on multimodal reliability.}
        \emph{(Left)} Adding visual information provides limited or even negative accuracy gains in some clinical reasoning categories.
        \emph{(Middle)} Post-training can increase overconfident errors, especially after SFT.
        \emph{(Right)} Fusion-hurt error ratios rise after post-training: 15.4\% to 23.8\% (Base init.) and 36.8\% to 47.1\% (SFT init.).
    }

    \label{fig:mig}
\end{figure*}

\begin{figure*}[h]
    \centering
    \includegraphics[width=0.9\linewidth]{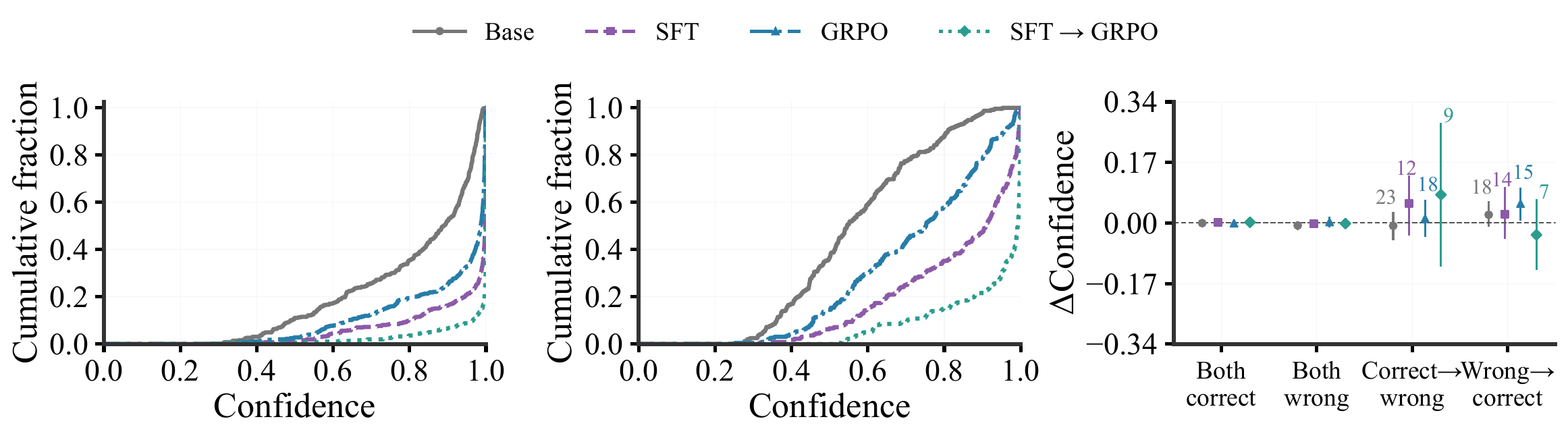}
    \caption{
    \textbf{Effects of Post-Training on Logits-derived Multimodal Confidence.}
    Cumulative distributions of logits-derived confidence for \emph{(left)} correct and \emph{(middle)} incorrect multimodal predictions across Base, SFT, GRPO, and SFT$\rightarrow$GRPO.
    \emph{(right)} Paired confidence changes ($\Delta c=c_{\mathrm{MM}}-c_{\mathrm{Text}}$) grouped by prediction correctness transitions, with 95\% bootstrap confidence intervals. Numbers indicate counts. Correct-to-wrong and wrong-to-correct transitions correspond to fusion-hurt and fusion-help, respectively.
    }
    \label{fig:confidence_inflation}
\end{figure*}

\section{Related Work}

\textbf{Medical LVLMs and Reasoning Benchmarks.}
General-purpose LVLMs such as Qwen-VL~\citep{Bai2025Qwen25VLTR,bai2025qwen3vl} and medical LVLMs such as MedGemma~\citep{sellergren2025medgemma} and Lingshu~\citep{xu2025lingshu} have demonstrated capabilities in medical visual understanding and reasoning. Medical VQA benchmarks range from single-image question answering, such as VQA-RAD~\citep{lau2018dataset} and PathVQA~\citep{he2020pathvqa}, to more complex multi-image diagnostic reasoning, as exemplified by MedThinkVQA~\citep{yao2026medical}. In our work, we investigate how modality integration and post-training affect prediction confidence.

\textbf{Calibration in Language Models.}
Prior work has investigated confidence estimation in LLMs~\citep{xiong2024can,kadavath2022language,zhu2023calibration} and shown that preference-based post-training can amplify verbalized overconfidence~\citep{leng2025taming}. Inference-time approaches estimate or refine confidence through response consistency~\citep{lyu2025calibrating,eisenschlos2024selectively}, visual self-assessment~\citep{xuan2025seeing}, or auxiliary expert models~\citep{du2025confidence}. Training-time approaches, such as VL-Calibration~\citep{xiao2026vl}, incorporate visual certainty into confidence optimization through token-level advantage reweighting. In contrast, CA-GRPO uses logits-derived confidence and cross-condition correctness signals to explicitly penalize overconfident multimodal errors.

\textbf{Multimodal Calibration.}
Prior work has examined cross-modal inconsistency, visual grounding failures, and modality-aware optimization~\citep{vansprang2026same,Liu_2025_CVPR,Zhang_2025_CVPR, Du_2026_CVPR,Hou_2026_CVPR}. Calibrating Multimodal Learning~\citep{ma2023calibrating} regularizes confidence under modality removal, while Visual Contrastive Decoding~\citep{leng2024mitigating} contrasts predictions under original and perturbed visual inputs to mitigate hallucinations at inference time. In contrast, CA-GRPO leverages correctness reversals between reduced-modality and multimodal predictions to impose additional confidence penalties on fusion-associated errors during training.

\section{Diagnosing Multimodal Reliability}

In this section, we examine how post-training affects visual integration and confidence. These analyses motivate the confidence- and fusion-aware training objective introduced in the next section.

\subsection{Measuring High-Confidence Errors}

We quantify high-confidence errors using $\mathrm{Overconf}@\tau$, the fraction of incorrect predictions assigned confidence at least $\tau$:

\begin{equation}
\mathrm{Overconf}@\tau 
= \frac{|\{ i : \hat{y}_i \ne y_i \ \land\ c_i \ge \tau \}|}{|\{ i : \hat{y}_i \ne y_i \}|}.
\label{eq:overconf_tau}
\end{equation}

\subsection{Training-Dependent Visual Gains}
\label{subsec:report_dominance}
Prior studies have documented text dominance in LVLMs, including medical settings where textual context can override or diminish the contribution of visual information~\citep{asadi2026mirage,Deng_2025_CVPR,wu2025language,buckley2026multimodal}. We examine the incremental accuracy gains from visual information on MedThinkVQA and ClinReason-5R across post-training settings.

\paragraph{Multimodal Incremental Gain.}
We quantify the incremental benefit of multimodal input over the strongest unimodal condition:
\begin{equation}
\mathrm{MIG}
=
\mathrm{Acc}_{M}
-
\max\!\left(\mathrm{Acc}_{I},\mathrm{Acc}_{R}\right),
\end{equation}
\noindent where $\mathrm{Acc}_{I}$, $\mathrm{Acc}_{R}$, and $\mathrm{Acc}_{M}$ denote image-only, report-only, and multimodal accuracy, respectively. Since report-only accuracy exceeds image-only accuracy in nearly all settings, MIG typically reflects the incremental benefit of adding visual information to reports.

As shown in Fig.~\ref{fig:mig}, visual gains on ClinReason-5R vary across reasoning categories and post-training strategies. Visual information contributes most clearly to longitudinal comparison, while reports account for much of the predictive performance in more text-driven categories. Meanwhile, overconfident errors vary across training stages, and fusion-hurt errors depend on training trajectories and initialization conditions (as shown in Fig.~\ref{fig:mig}). These findings suggest that post-training does not necessarily improve multimodal reliability, as its effects on visual integration and confidence depend on the training configuration. Further analyses of clinical reasoning, model architectures, and image resolutions appear in Supplementary Secs.~1--2.

\subsection{Post-Training and Confidence Inflation}
\label{subsec:calibration_modalities}

We examine how standard post-training strategies affect multimodal confidence distributions. We derive confidence from normalized answer probabilities and separately analyze correct and incorrect predictions.

As shown in Fig.~\ref{fig:confidence_inflation}, post-trained models generally exhibit higher confidence, including on incorrect predictions. Compared with Base, SFT and GRPO produce more concentrated high-confidence errors, with SFT$\rightarrow$GRPO showing the strongest shift. We further examine the effect of adding visual information by comparing multimodal and text-only predictions on the same cases. Figure~\ref{fig:confidence_inflation} (right) categorizes predictions into four correctness transitions: both correct, both wrong, correct-to-wrong, and wrong-to-correct. Notably, some correct-to-wrong transitions show increased confidence, suggesting that post-training influences how models integrate visual information.

As shown in Fig.~\ref{fig:mig}, multimodal overconfidence also varies across reasoning categories and training stages. Temporal and numerical reasoning exhibit the most pronounced overconfidence. Together with the MIG analysis, these findings suggest that categories benefiting more from visual information may also be more susceptible to confidence inflation under multimodal integration.

\begin{takeaway}{Takeaway 1}
Adding visual information does not necessarily improve multimodal reliability. Even when overall accuracy improves, post-training can reduce the relative benefit of multimodal over unimodal inputs and amplify confidence in incorrect predictions.
\end{takeaway}

\begin{figure*}[t]
    \centering
    \includegraphics[width=0.9\linewidth]{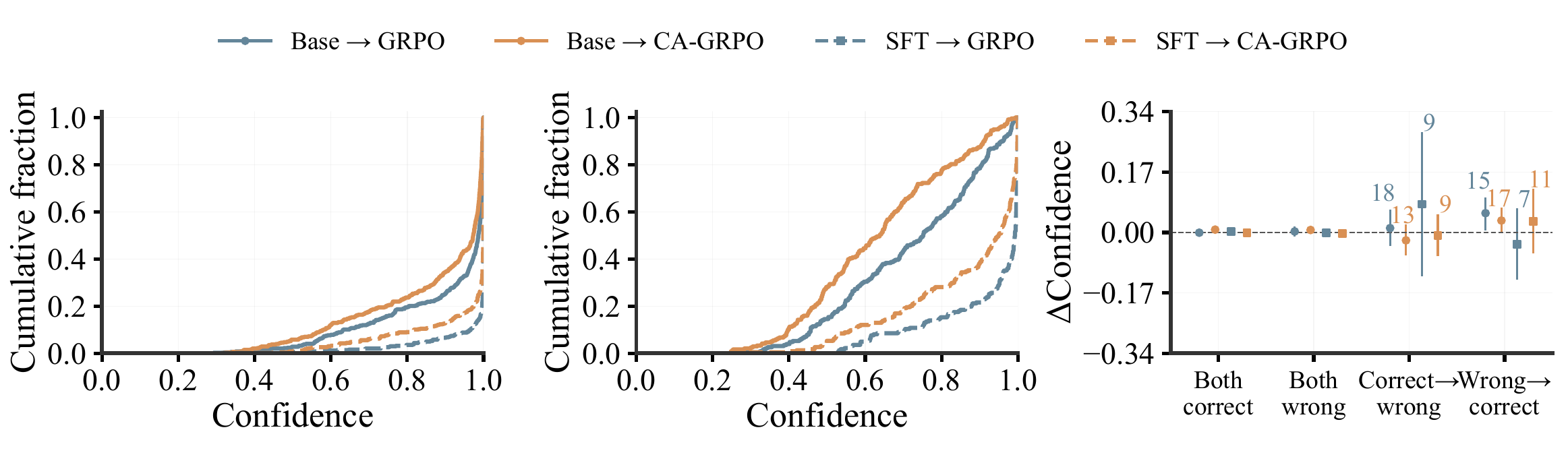}
    \caption{
    \textbf{Mitigating Multimodal Overconfidence.} Cumulative distributions of logits-derived confidence for \emph{(left)} correct and \emph{(middle)} incorrect multimodal predictions. \emph{(right)} Paired logits confidence changes ($\Delta c = c_{\mathrm{MM}} - c_{\mathrm{Text}}$) across correctness transitions, with 95\% bootstrap confidence intervals. Correct-to-wrong and wrong-to-correct transitions correspond to fusion-hurt and fusion-help, respectively.
    }
    \label{fig:mitigation_logits}
\end{figure*}

\section{Methodology}

In this section, we introduce a confidence- and fusion-aware post-training objective. The objective penalizes overconfident errors, with additional penalties when multimodal predictions are incorrect despite correct predictions under reduced-modality inputs.

\subsection{Confidence- and Fusion-Aware Optimization}
\label{sec:grpo_variant}

Post-training can make medical LVLMs more confident without necessarily making their use of visual information more reliable. We identify overconfident multimodal prediction reversals as a critical failure mode and explicitly target them during policy optimization. To address these failures, we introduce \emph{Overconfidence Suppression} to penalize confidence in incorrect predictions and a \emph{Fusion-Aware Penalty} to strengthen this penalty when correctness deteriorates under multimodal input.

\subsection{Overconfidence Suppression}
To suppress overconfidence on incorrect predictions, we combine a soft penalty with an upper-tail penalty. For closed-ended tasks, confidence $c$ is the softmax probability of the selected answer over candidate choices. For open-ended tasks, $c$ is the geometric mean of generated token probabilities over valid answer tokens. Full definitions and token-masking details are provided in Supplementary Sec.~3.3.

Let $\tau\in(0,1)$ denote the confidence threshold, $\gamma>0$ control the tail shape, and $(x)_{+}=\max(x,0)$. The nonnegative coefficients $\lambda_{\mathrm{neg}}$ and $\lambda_{\mathrm{over}}$ control the penalty strengths.

{\small
\begin{equation}
R_{\mathrm{neg}}
=
-\mathbb{I}[\hat{y}\neq y]
\left[
\lambda_{\mathrm{neg}}c
+
\lambda_{\mathrm{over}}
\left(
\frac{(c-\tau)_{+}}{1-\tau}
\right)^{\gamma}
\right],
\end{equation}
}

The soft term assigns a penalty proportional to confidence for every incorrect prediction. The tail term adds a penalty only when $c>\tau$. For $\gamma>1$, its slope increases with confidence, concentrating the additional penalty near $c=1$.

\subsection{Fusion-Aware Penalty}
We compare predictions across input conditions and assign an additional confidence-dependent penalty when a full multimodal prediction is incorrect despite a correct reduced-modality prediction.

For each instance $i$, let $\mathcal{U}_i$ denote the set of available reduced-modality conditions. Let $\hat{y}_i^{M}$ denote the prediction under the full multimodal input and $\hat{y}_i^{u}$ the prediction under condition $u\in\mathcal{U}_i$. We define

\begin{equation}
\mathbb{I}_{\mathrm{fh},i}
=
\mathbb{I}
\left[
\hat{y}_i^{M}\neq y_i
\;\land\;
\exists u\in\mathcal{U}_i:
\hat{y}_i^{u}=y_i
\right].
\label{eq:fusion_hurt}
\end{equation}

\noindent The corresponding penalty is

\begin{equation}
R_{\mathrm{mm}}
=
-\lambda_{\mathrm{fh}}
c_i^{M}
\mathbb{I}_{\mathrm{fh},i}
\end{equation}

\noindent where $c_i^{M}$ is the confidence score of the multimodal prediction and $\lambda_{\mathrm{fh}}\geq0$ controls the penalty strength.

\subsection{Overall Objective}
To preserve the task-learning signal, we retain a correctness-dependent base reward $R_{\mathrm{base}}$, assigning $r_{\mathrm{corr}}>0$
to correct predictions and $r_{\mathrm{wrong}}<0$
otherwise, to preserve the task-learning signal.

For open-ended tasks, we additionally use a length penalty $R_{\mathrm{len}}=-\lambda_{\mathrm{len}}\max(0,|\hat{y}|-L_0)$, where $|\hat{y}|$ is the token count of the normalized extracted answer and $L_0$ is a length tolerance. For closed-ended tasks, $R_{\mathrm{len}}=0$.

Unlike standard SFT, CA-GRPO explicitly targets overconfident errors and harmful multimodal prediction reversals within the GRPO framework~\citep{song2025rl}. The resulting objective combines the standard correctness reward with confidence- and reversal-aware penalties: $R_{\mathrm{total}}=R_{\mathrm{base}}+R_{\mathrm{neg}} +R_{\mathrm{mm}}+R_{\mathrm{len}}$. We use this reward to compute group-relative advantages for policy optimization.

\subsection{Theoretical Motivation}
Adding visual information can correct some predictions while making others incorrect, so aggregate accuracy gains may hide harmful fusion. Taking report-only predictions as the reference, the multimodal accuracy change decomposes as $\mathrm{Acc}_M-\mathrm{Acc}_R =\Pr(\mathrm{Help}_R)-\Pr(\mathrm{Hurt}_R)$, showing that aggregate gains may conceal harmful correctness reversals.

For the fusion-hurt indicator $I_{\mathrm{fh}}$ and multimodal confidence $c_M\in[0,1]$, we have $\Pr(I_{\mathrm{fh}}=1,c_M\geq\tau) \leq \mathbb{E}[c_M I_{\mathrm{fh}}]/\tau$ for any $\tau\in(0,1]$. Thus, the fusion-aware penalty targets an upper bound on high-confidence fusion-hurt risk, although excessive penalization may suppress beneficial visual corrections. Proofs and trade-off analysis are in Supplementary Sec.~4.

\section{Experiments}
\label{sec:experiments}

In this section, we investigate the complementary effects of confidence- and fusion-aware rewards and evaluate CA-GRPO against representative inference- and training-time methods, spanning text-only and multimodal approaches.

\begin{table*}[t]
\centering
\caption{
Comparison results (mean $\pm$ std over three seeds). $\Delta$ is relative to \textit{Ref.} within each block. \textbf{Sampling-based estimates (SC@10$^{*}$ and AvgBLEU@10$^{*}$) are included as complementary references rather than matched verbalized-confidence baselines.}
}
\footnotesize
\setlength{\tabcolsep}{1mm}
\begin{tabular*}{\textwidth}{
@{\extracolsep{\fill}}
lcccc
>{\columncolor{deltablue}}c
>{\columncolor{deltablue}}c
>{\columncolor{deltablue}}c@{}
}
\toprule
\textbf{Method}
& \textbf{Accuracy} $\uparrow$
& \textbf{ECE} $\downarrow$
& \textbf{AURC} $\downarrow$
& \textbf{Overconf@0.9} $\downarrow$
& $\Delta$ \textbf{Acc.} $\uparrow$ 
& $\Delta$ \textbf{Overconf@0.9} $\downarrow$
& \textbf{Rel. Time} $\downarrow$
\\
\midrule

\multicolumn{8}{@{}l@{}}{\textbf{MedThinkVQA: BASE initialization}} \\

GRPO \textit{(Ref.)}
& 0.676
& 0.190
& 0.280
& 0.407
& --
& -- 
& 1.00$\times$ \\

\textcolor{black!70}{GRPO + SC@10$^{*}$~\citep{lyu2025calibrating}}
& \textcolor{black!70}{0.679 $\pm$ 0.004}
& \textcolor{black!70}{0.239 $\pm$ 0.006}
& \textcolor{black!70}{0.230 $\pm$ 0.004}
& \textcolor{black!70}{0.540 $\pm$ 0.024}
& \textcolor{black!70}{+0.003} & \textcolor{black!70}{+0.133} & \textcolor{black!70}{1.53$\times$} \\

\textcolor{black!70}{GRPO + AvgBLEU@10$^{*}$~\citep{eisenschlos2024selectively}}
& \textcolor{black!70}{0.667 $\pm$ 0.002}
& \textcolor{black!70}{0.130 $\pm$ 0.005}
& \textcolor{black!70}{0.143 $\pm$ 0.003}
& \textcolor{black!70}{0.251 $\pm$ 0.005}
& \textcolor{black!70}{-0.009} & \textcolor{black!70}{-0.156} & \textcolor{black!70}{1.08$\times$} \\

GRPO + V-CAP~\citep{xuan2025seeing}
& 0.645 $\pm$ 0.044
& 0.241 $\pm$ 0.039
& 0.318 $\pm$ 0.065
& 0.564 $\pm$ 0.018
& -0.031 & +0.157 & 6.31$\times$ \\

VL-Calibration~\citep{xiao2026vl}
& 0.672 $\pm$ 0.064
& 0.187 $\pm$ 0.027
& 0.218 $\pm$ 0.016
& 0.371 $\pm$ 0.035
& \underline{-0.004} & -0.036 & 1.00$\times$ \\

RLCR~\citep{ICLR2026_615675cc}
& 0.654 $\pm$ 0.003
& 0.229 $\pm$ 0.017
& 0.215 $\pm$ 0.006
& 0.259 $\pm$ 0.043
& -0.022 & \underline{-0.148} & 1.00$\times$ \\

\textbf{BASE $\rightarrow$ CA-GRPO}
& 0.701 $\pm$ 0.015
& 0.152 $\pm$ 0.025
& 0.194 $\pm$ 0.084
& 0.257 $\pm$ 0.032
& \textbf{+0.025} & \textbf{-0.150} & 1.00$\times$ \\

\midrule

\multicolumn{8}{@{}l@{}}{\textbf{MedThinkVQA: SFT initialization}} \\

SFT \textit{(Ref.)}
& 0.654
& 0.220
& 0.289
& 0.598
& --
& -- 
& 1.00$\times$ \\

\textcolor{black!70}{SFT + SC@10$^{*}$~\citep{lyu2025calibrating}}
& \textcolor{black!70}{0.676 $\pm$ 0.002}
& \textcolor{black!70}{0.281 $\pm$ 0.003}
& \textcolor{black!70}{0.275 $\pm$ 0.004}
& \textcolor{black!70}{0.843 $\pm$ 0.011}
& \textcolor{black!70}{+0.022} 
& \textcolor{black!70}{+0.245} 
& \textcolor{black!70}{1.53$\times$} \\

\textcolor{black!70}{SFT + AvgBLEU@10$^{*}$~\citep{eisenschlos2024selectively}}
& \textcolor{black!70}{0.669 $\pm$ 0.000}
& \textcolor{black!70}{0.250 $\pm$ 0.002}
& \textcolor{black!70}{0.118 $\pm$ 0.003}
& \textcolor{black!70}{0.756 $\pm$ 0.005}
& \textcolor{black!70}{+0.015} & \textcolor{black!70}{+0.158} & \textcolor{black!70}{1.08$\times$} \\

SFT + V-CAP~\citep{xuan2025seeing}
& 0.675 $\pm$ 0.004
& 0.228 $\pm$ 0.005
& 0.270 $\pm$ 0.011
& 0.495 $\pm$ 0.071
& +0.021 & -0.103 & 6.31$\times$ \\

SFT $\rightarrow$ GRPO
& 0.691 $\pm$ 0.025
& 0.147 $\pm$ 0.031
& 0.277 $\pm$ 0.012
& 0.496 $\pm$ 0.046
& \underline{+0.037} & -0.102 & 1.00$\times$ \\

VL-Calibration~\citep{xiao2026vl}
& 0.687 $\pm$ 0.039
& 0.208 $\pm$ 0.031
& 0.240 $\pm$ 0.011
& 0.563 $\pm$ 0.059
& +0.033 & -0.035 & 1.00$\times$ \\

RLCR~\citep{ICLR2026_615675cc}
& 0.658 $\pm$ 0.002
& 0.222 $\pm$ 0.019
& 0.219 $\pm$ 0.022
& 0.393 $\pm$ 0.052
& +0.004 & \underline{-0.205} & 1.00$\times$ \\

\textbf{SFT $\rightarrow$ CA-GRPO}
& 0.693 $\pm$ 0.010
& 0.150 $\pm$ 0.011
& 0.247 $\pm$ 0.015
& 0.323 $\pm$ 0.016
& \textbf{+0.039} & \textbf{-0.275} & 1.00$\times$ \\

\midrule
\multicolumn{8}{@{}l@{}}{\textbf{VQA-RAD}} \\

GRPO \textit{(Ref.)}
& 0.546 $\pm$ 0.026
& 0.360 $\pm$ 0.056
& 0.401 $\pm$ 0.025
& 0.447 $\pm$ 0.041
& --
& -- 
& 1.00$\times$ \\

\textcolor{black!70}{GRPO + SC@10$^{*}$~\citep{lyu2025calibrating}}
& \textcolor{black!70}{0.562 $\pm$ 0.008}
& \textcolor{black!70}{0.187 $\pm$ 0.009}
& \textcolor{black!70}{0.278 $\pm$ 0.005}
& \textcolor{black!70}{0.295 $\pm$ 0.029}
& \textcolor{black!70}{+0.016}
& \textcolor{black!70}{-0.152} 
& \textcolor{black!70}{4.40$\times$} \\

\textcolor{black!70}{GRPO + AvgBLEU@10$^{*}$~\citep{eisenschlos2024selectively}}
& \textcolor{black!70}{0.557 $\pm$ 0.005}
& \textcolor{black!70}{0.301 $\pm$ 0.007}
& \textcolor{black!70}{0.274 $\pm$ 0.008}
& \textcolor{black!70}{0.346 $\pm$ 0.008}
& \textcolor{black!70}{+0.011}
& \textcolor{black!70}{-0.101} 
& \textcolor{black!70}{4.60$\times$} \\

GRPO + V-CAP~\citep{xuan2025seeing}
& 0.506 $\pm$ 0.003
& 0.359 $\pm$ 0.009
& 0.469 $\pm$ 0.046
& 0.323 $\pm$ 0.077
& -0.040
& \underline{-0.124} 
& 3.40$\times$ \\ 

VL-Calibration~\citep{xiao2026vl}
& 0.524 $\pm$ 0.053
& 0.529 $\pm$ 0.084
& 0.563 $\pm$ 0.057
& 0.326 $\pm$ 0.012
& \underline{-0.022}
& -0.121
& 1.00$\times$ \\

\textbf{CA-GRPO}
& $0.570 \pm 0.059$ 
& $0.230 \pm 0.018$ 
& $0.336 \pm 0.006$ 
& $0.218 \pm 0.037$
& \textbf{+0.024}
& \textbf{-0.229} 
& 1.00$\times$ \\

\midrule

\multicolumn{8}{@{}l@{}}{\textbf{PathVQA}} \\

GRPO \textit{(Ref.)}
& 0.451 $\pm$ 0.025
& 0.462 $\pm$ 0.032
& 0.509 $\pm$ 0.023
& 0.893 $\pm$ 0.043
& --
& -- 
& 1.00$\times$ \\

\textcolor{black!70}{GRPO + SC@10$^{*}$~\citep{lyu2025calibrating}}
& \textcolor{black!70}{0.453 $\pm$ 0.009}
& \textcolor{black!70}{0.250 $\pm$ 0.005}
& \textcolor{black!70}{0.321 $\pm$ 0.002}
& \textcolor{black!70}{0.206 $\pm$ 0.003}
& \textcolor{black!70}{+0.002}
& \textcolor{black!70}{-0.687} 
& \textcolor{black!70}{9.18$\times$} \\

\textcolor{black!70}{GRPO + AvgBLEU@10$^{*}$~\citep{eisenschlos2024selectively}}
& \textcolor{black!70}{0.423 $\pm$ 0.003}
& \textcolor{black!70}{0.225 $\pm$ 0.003}
& \textcolor{black!70}{0.355 $\pm$ 0.001}
& \textcolor{black!70}{0.094 $\pm$ 0.004}
& \textcolor{black!70}{-0.028}
& \textcolor{black!70}{-0.799} 
& \textcolor{black!70}{9.20$\times$} \\

GRPO + V-CAP~\citep{xuan2025seeing}
& 0.406 $\pm$ 0.004
& 0.533 $\pm$ 0.002
& 0.685 $\pm$ 0.006
& 0.224 $\pm$ 0.036
& -0.045
& \underline{-0.669} 
& 5.54$\times$ \\

VL-Calibration~\citep{xiao2026vl}
& 0.441 $\pm$ 0.029
& 0.583 $\pm$ 0.019
& 0.686 $\pm$ 0.020
& 0.551 $\pm$ 0.130
& \underline{-0.010}
& -0.342
& 1.00$\times$ \\

\textbf{CA-GRPO}
& 0.464 $\pm$ 0.039
& 0.262 $\pm$ 0.083
& 0.375 $\pm$ 0.079
& 0.201 $\pm$ 0.071
& \textbf{+0.013}
& \textbf{-0.692}
& 1.00$\times$ \\

\bottomrule
\end{tabular*}
\textit{Note.} Verbalized confidence is used except for SC@10 and AvgBLEU@10, which estimate confidence from ten stochastic generations under \textbf{a different evaluation protocol}. RLCR targets text-based QA and is not directly
applied to image-grounded VQA-RAD and PathVQA.
\label{tab:comparison_exp}
\end{table*}

\begin{figure*}[t]
    \centering
    \includegraphics[width=0.9\linewidth]{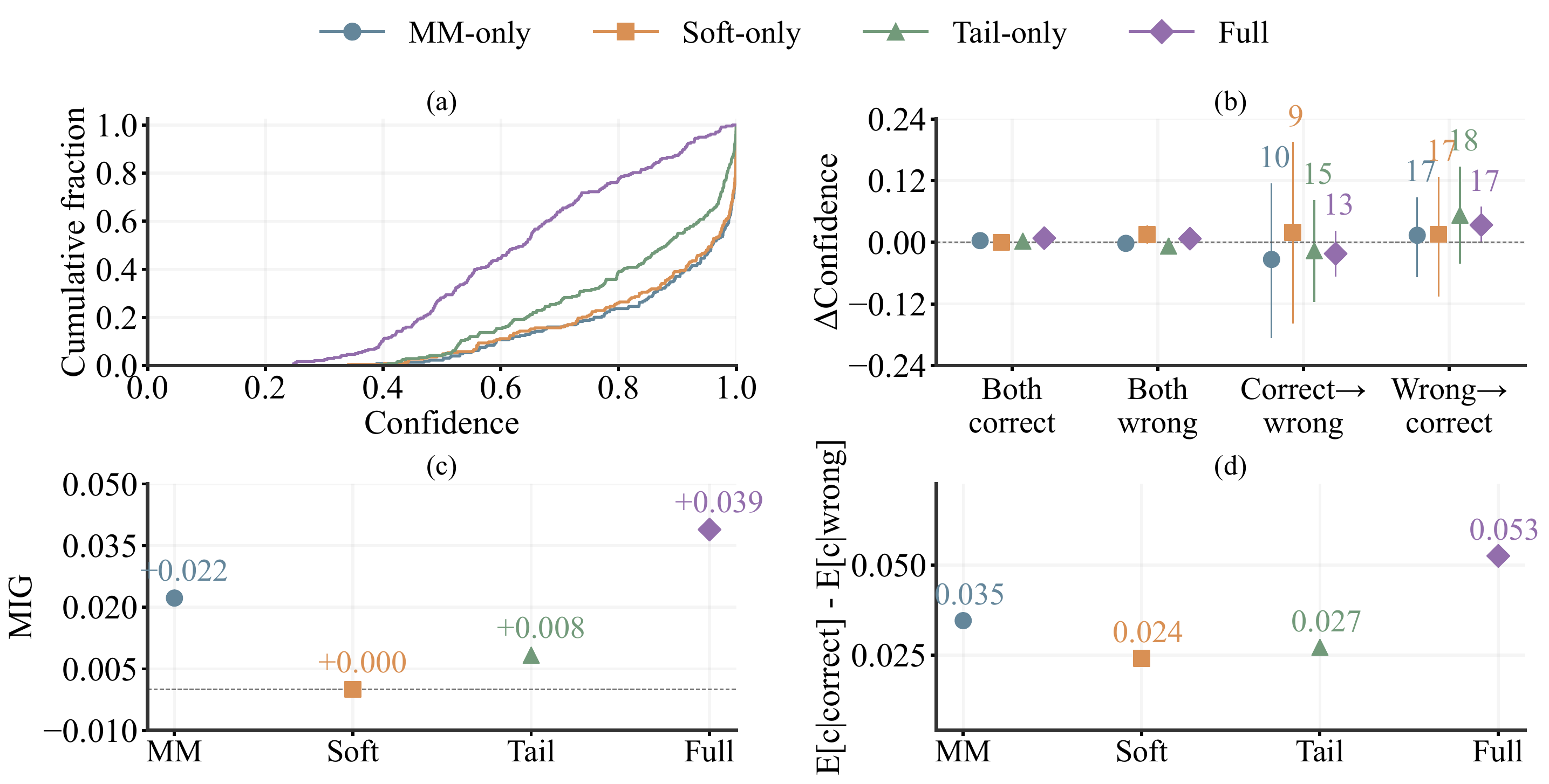}
    \caption{
    \textbf{Ablation study of CA-GRPO under Base initialization.}
    \emph{(a)} Cumulative distributions of logits-derived confidence for incorrect multimodal predictions. \emph{(b)} Paired confidence differences ($\Delta c = c_{\mathrm{MM}} - c_{\mathrm{Text}}$) across correctness transitions, with 95\% bootstrap confidence intervals. Correct-to-wrong and wrong-to-correct transitions correspond to fusion-hurt and fusion-help, respectively; numbers indicate sample counts. \emph{(c)} Accuracy gains from visual information across reward components. \emph{(d)} Verbalized confidence separation between correct and incorrect multimodal predictions.
    }
    \label{fig:ablation_base}

\end{figure*}

\begin{table*}[t]
\centering
\caption{
Ablation study of CA-GRPO. Results are reported as mean $\pm$ standard deviation over three seeds.
}
\label{tab:ablation_exp}
\footnotesize
\setlength{\tabcolsep}{4pt}
\renewcommand{\arraystretch}{1.03}

\begin{tabular*}{\textwidth}{
@{\extracolsep{\fill}}lcccc@{}
}
\toprule
\textbf{Method}
& \textbf{Acc.} $\uparrow$
& \textbf{ECE} $\downarrow$
& \textbf{AURC} $\downarrow$
& \textbf{Overconf@0.9} $\downarrow$ \\
\midrule

\multicolumn{5}{@{}l}{
\textbf{MedThinkVQA: BASE initialization}
} \\

\rowcolor{fullblue}
BASE $\rightarrow$ CA-GRPO (Tail + Soft + MM)
& $\mathbf{0.701} \pm 0.015$
& $\mathbf{0.152} \pm 0.025$
& $\mathbf{0.194} \pm 0.084$
& $\mathbf{0.257} \pm 0.032$ \\

\rowcolor{ablorange}
BASE $\rightarrow$ CA-GRPO (Soft + Tail)
& $0.698 \pm 0.019$
& $0.176 \pm 0.018$
& $0.280 \pm 0.015$
& $0.366 \pm 0.013$ \\

BASE $\rightarrow$ CA-GRPO (Global)
& $0.669 \pm 0.019$
& $0.212 \pm 0.015$
& $0.325 \pm 0.014$
& $\underline{0.347} \pm 0.043$ \\

BASE $\rightarrow$ CA-GRPO (Tail only)
& $\mathbf{0.701} \pm 0.012$
& $0.177 \pm 0.040$
& $0.271 \pm 0.050$
& $0.351 \pm 0.062$ \\

BASE $\rightarrow$ CA-GRPO (Soft only)
& $0.694 \pm 0.018$
& $0.180 \pm 0.021$
& $0.275 \pm 0.015$
& $0.380 \pm 0.028$ \\

BASE $\rightarrow$ CA-GRPO (MM only)
& $\underline{0.700} \pm 0.017$
& $\underline{0.172} \pm 0.007$
& $\underline{0.247} \pm 0.030$
& $0.405 \pm 0.053$ \\

\midrule

\multicolumn{5}{@{}l}{
\textbf{MedThinkVQA: SFT initialization}
} \\

\rowcolor{fullblue}
SFT $\rightarrow$ CA-GRPO (Tail + Soft + MM)
& $\mathbf{0.693} \pm 0.010$
& $\mathbf{0.150} \pm 0.011$
& $\mathbf{0.247} \pm 0.015$
& $\mathbf{0.323} \pm 0.016$ \\

\rowcolor{ablorange}
SFT $\rightarrow$ CA-GRPO (Soft + Tail)
& $0.687 \pm 0.016$
& $\underline{0.158} \pm 0.006$
& $\underline{0.266} \pm 0.016$
& $\underline{0.324} \pm 0.029$ \\

SFT $\rightarrow$ CA-GRPO (Global)
& $0.666 \pm 0.018$
& $0.176 \pm 0.071$
& $0.311 \pm 0.029$
& $0.336 \pm 0.014$ \\

SFT $\rightarrow$ CA-GRPO (Tail only)
& $0.677 \pm 0.047$
& $0.180 \pm 0.045$
& $0.290 \pm 0.009$
& $0.331 \pm 0.041$ \\

SFT $\rightarrow$ CA-GRPO (Soft only)
& $0.672 \pm 0.011$
& $0.162 \pm 0.014$
& $0.268 \pm 0.013$
& $0.381 \pm 0.049$ \\

SFT $\rightarrow$ CA-GRPO (MM only)
& $\underline{0.688} \pm 0.034$
& $0.179 \pm 0.005$
& $0.301 \pm 0.027$
& $0.420 \pm 0.024$ \\

\midrule

\multicolumn{5}{@{}l}{
\textbf{VQA-RAD}
} \\

\rowcolor{fullblue}
CA-GRPO (Tail + Soft + MM)
& $\mathbf{0.570} \pm 0.059$
& $\mathbf{0.230} \pm 0.018$
& $0.336 \pm 0.006$
& $0.218 \pm 0.037$ \\

\rowcolor{ablorange}
CA-GRPO (Soft + Tail)
& $0.560 \pm 0.035$
& $0.336 \pm 0.038$
& $0.427 \pm 0.049$
& $0.265 \pm 0.028$ \\

CA-GRPO (Global)
& $0.525 \pm 0.045$
& $0.360 \pm 0.059$
& $0.425 \pm 0.073$
& $0.239 \pm 0.029$ \\

CA-GRPO (Tail only)
& $0.560 \pm 0.029$
& $\underline{0.252} \pm 0.020$
& $\underline{0.334} \pm 0.016$
& $\mathbf{0.105} \pm 0.026$ \\

CA-GRPO (Soft only)
& $0.559 \pm 0.021$
& $0.315 \pm 0.022$
& $0.407 \pm 0.039$
& $\underline{0.200} \pm 0.055$ \\

CA-GRPO (MM only)
& $\underline{0.562} \pm 0.054$
& $0.317 \pm 0.019$
& $\mathbf{0.323} \pm 0.010$
& $0.336 \pm 0.039$ \\

\midrule

\multicolumn{5}{@{}l}{
\textbf{PathVQA}
} \\

\rowcolor{fullblue}
CA-GRPO (Tail + Soft + MM)
& $\underline{0.464} \pm 0.039$
& $\mathbf{0.262} \pm 0.083$
& $\mathbf{0.375} \pm 0.079$
& $\mathbf{0.201} \pm 0.071$ \\

\rowcolor{ablorange}
CA-GRPO (Soft + Tail)
& $\mathbf{0.467} \pm 0.042$
& $\underline{0.391} \pm 0.032$
& $0.483 \pm 0.018$
& $\underline{0.449} \pm 0.017$ \\

CA-GRPO (Global)
& $0.439 \pm 0.014$
& $0.449 \pm 0.015$
& $\underline{0.389} \pm 0.085$
& $0.510 \pm 0.065$ \\

CA-GRPO (Tail only)
& $0.450 \pm 0.034$
& $0.462 \pm 0.045$
& $0.428 \pm 0.024$
& $0.575 \pm 0.045$ \\

CA-GRPO (Soft only)
& $0.452 \pm 0.038$
& $0.448 \pm 0.018$
& $0.513 \pm 0.030$
& $0.725 \pm 0.064$ \\

CA-GRPO (MM only)
& $0.455 \pm 0.020$
& $0.440 \pm 0.012$
& $0.518 \pm 0.019$
& $0.766 \pm 0.054$ \\

\bottomrule
\end{tabular*}

\vspace{2pt}
\parbox{\textwidth}{\footnotesize
\textit{Note.}
Confidence-based metrics are computed from verbalized confidence. Bold and underlined values indicate the best and second-best mean results within each block, respectively. Light blue highlights the full objective; light orange highlights its counterpart without the fusion-aware penalty.
}
\end{table*}

\subsection{Experimental Settings}
We evaluate CA-GRPO on three medical VQA benchmarks, with ClinReason-5R serving as a complementary clinical reasoning probe. MedThinkVQA provides a closed-ended setting with aligned images, reports, and questions, serving as our primary diagnostic testbed. VQA-RAD and PathVQA extend evaluation to free-form answer generation in radiology and pathology, respectively.

We use accuracy and Overconf@0.9 as our primary metrics for predictive performance and overconfidence. We additionally report ECE for confidence--accuracy alignment and AURC for selective prediction performance~\citep{geifman2017selective, geifman2019selectivenet, chidambaram2024flawed}.

\subsection{Comparison with Baselines}
\label{subsec:comparison_exp}

We compare CA-GRPO with representative inference-time and training-time calibration methods developed for text-only and multimodal models. SC@10~\citep{lyu2025calibrating} and AvgBLEU@10~\citep{eisenschlos2024selectively} estimate confidence from repeated generations, while V-CAP~\citep{xuan2025seeing} uses visual self-assessment to guide answer generation. MMBoundary~\citep{he2025mmboundary} requires annotated reasoning chains and step-level confidence supervision unavailable in our experimental setting. Several other related methods~\citep{Hou_2026_CVPR,Du_2026_CVPR} lacked publicly available official implementations when we conducted the experiments. Our training-time baselines include VL-Calibration~\citep{xiao2026vl}, which combines KL-based visual certainty estimation with GRPO for multimodal models, and RLCR~\citep{ICLR2026_615675cc}, originally developed for text-only models.

\textbf{Closed-ended clinical reasoning.}
Table~\ref{tab:comparison_exp} and Figure~\ref{fig:mitigation_logits} show that CA-GRPO outperforms standard GRPO under both initialization settings without increasing inference time. Under BASE initialization, CA-GRPO increases accuracy from 0.676 to 0.701 while reducing Overconf@0.9 from 0.407 to 0.257. Under SFT initialization, it increases accuracy from 0.691 to 0.693 and reduces Overconf@0.9 from 0.496 to 0.323. On closed-ended tasks, CA-GRPO reaches peak validation accuracy with approximately 40\% fewer training steps than standard GRPO. On ClinReason-5R, CA-GRPO reduces the proportion of fusion-hurt errors relative to standard GRPO under different initializations, improving modality fusion benefits and suppressing overconfidence across five clinical reasoning categories (Supplementary Sec.~1.4 and Fig.~2). On Lingshu-7B, it also mitigates confidence increases associated with harmful text-to-multimodal prediction reversals (Supplementary Sec.~2.1, Figs.~5--6).

\textbf{Open-ended medical VQA.}
Table~\ref{tab:comparison_exp} shows that the effectiveness of inference-time calibration depends on both answer-space structure and inference budget. On VQA-RAD, where answers are typically short and relatively constrained, SC@10 and AvgBLEU@10 provide modest accuracy gains and improve calibration. Nevertheless, CA-GRPO achieves the highest accuracy and the lowest Overconf@0.9 while retaining standard single-pass inference. Compared with GRPO, it improves accuracy by $0.024$ and reduces Overconf@0.9 by $0.229$, whereas the sampling-based methods require more inference time.

On PathVQA, the diverse answer space reduces agreement across repeated generations, yielding conservatively low sampling-based confidence estimates. This diversity also limits majority-vote improvements while increasing inference time by approximately ninefold. CA-GRPO instead improves accuracy by $0.013$ and reduces Overconf@0.9 from $0.893$ to $0.201$ under single-pass decoding. AvgBLEU@10 achieves the lowest Overconf@0.9, but reduces accuracy by $0.028$ and incurs a comparable $9.20\times$ inference cost. V-CAP similarly reduces overconfidence but degrades accuracy and requires multi-stage inference. Overall, CA-GRPO provides a favorable trade-off between accuracy, overconfidence, and inference efficiency.

\begin{takeaway}{Takeaway 2}
Post-training can jointly address confidence calibration and visual integration. By explicitly penalizing overconfident errors and harmful prediction reversals under multimodal fusion, CA-GRPO improves the use of visual information while maintaining accuracy.
\end{takeaway}

\subsection{Ablation and Mechanism Analysis}
\label{subsec:ablation_exp}

We ablate the soft error-conditioned, upper-tail, and fusion-hurt penalties, comparing the full objective with Soft + Tail (without the fusion-hurt term) and a global confidence penalty independent of correctness.

The fusion-hurt term improves ECE and AURC across all four settings while largely preserving accuracy, with further reductions in Overconf@0.9. These results highlight the complementary value of cross-condition correctness signals beyond generic confidence suppression. Additional details are provided in Supplementary Sec.~3.

\textbf{Closed-ended clinical reasoning.}
As shown in Table~\ref{tab:ablation_exp} and Figure~\ref{fig:ablation_base}, the individual components exhibit complementary effects. The fusion-aware penalty primarily improves MIG and accuracy but is insufficient to suppress high-confidence errors on its own. The tail penalty targets high-confidence errors and improves the separation between correct and incorrect predictions in logits-derived confidence, whereas the soft penalty improves average calibration, particularly under SFT initialization. Both the tail and soft penalties also yield modest MIG gains.

\textbf{Open-ended medical VQA.}
Table~\ref{tab:ablation_exp} shows that individual penalties may optimize a particular uncertainty metric, whereas the complete objective provides the best trade-off across datasets. On VQA-RAD, the complete objective achieves the highest mean accuracy and reduces Overconf@0.9 from $0.447$ under standard GRPO to $0.218$. The full objective achieves the lowest ECE. On PathVQA, the full objective achieves mean accuracy comparable to the best-performing partial variants, while substantially improving AURC, ECE, and Overconf@0.9.

\subsection{Logits-Verbal Confidence Correspondence}

\begin{figure}[t]
    \centering
    \includegraphics[width=\linewidth]{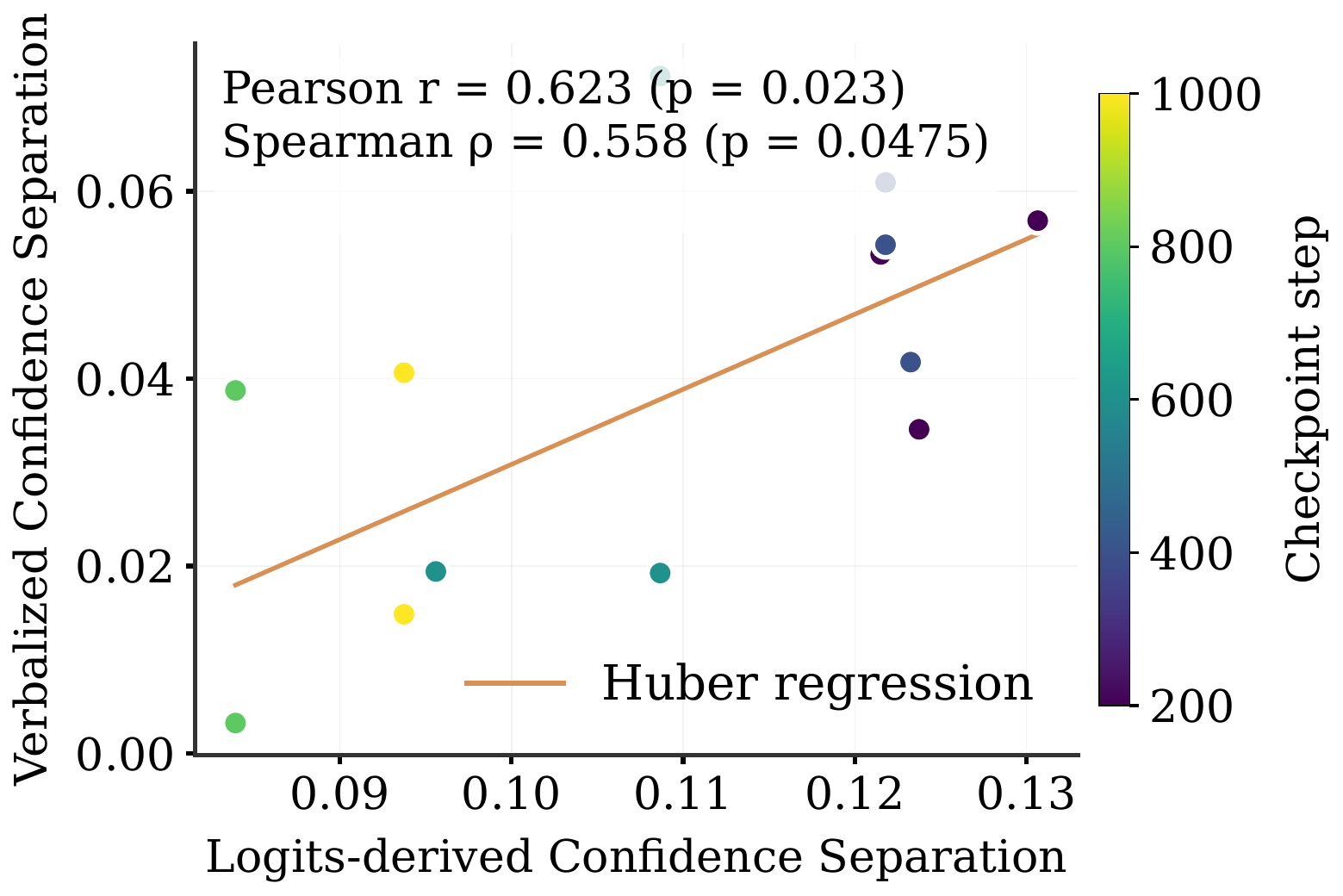}
    \caption{Logits--verbal confidence correspondence.}
    \label{fig:logits_verbal_corr}
\end{figure}

We further investigate whether improvements in logits-based confidence discrimination are reflected in verbalized confidence. We measure confidence separation as
\begin{equation}
    S = \mathbb{E}[c \mid \mathrm{correct}]
    - \mathbb{E}[c \mid \mathrm{wrong}],
\end{equation}
\noindent where $c$ denotes either logits-derived or verbalized confidence under multimodal inference.

As shown in Fig.~\ref{fig:logits_verbal_corr}, the two confidence representations exhibit a moderate positive correlation across evaluated training steps. Due to the linguistic uncertainty and variances~\citep{kuhn2023semantic}, improvements in logits-based confidence discrimination do not necessarily translate directly into verbalized confidence, highlighting the limitations of using logits confidence as a complete proxy for verbalized uncertainty. A supplementary comparison with post-hoc temperature scaling further illustrates that improved average calibration does not necessarily imply fewer high-confidence errors (Supplementary Sec.~1.5 and Supplementary Table~2).

\begin{takeaway}{Takeaway 3}
Improved logits-level confidence--correctness separation is accompanied by better verbalized-confidence alignment.
\end{takeaway}
\section{Limitations}
Our study has three main limitations. First, report dominance may partly reflect the information structure of radiology, since reports summarize salient visual findings. Reliance on reports is therefore not inherently undesirable. However, similar textual reliance has been observed in general multimodal benchmarks~\citep{Deng_2025_CVPR, asadi2026mirage}. Second, computational constraints limit our experiments to models with fewer than 10B parameters. Evaluation at larger scales and further analysis of logits–verbal confidence correspondence are left for future work. Finally, our evaluation focuses on medical VQA benchmarks. Assessing whether the observed reliability improvements translate into better clinician decisions requires dedicated studies in clinical workflows.

\section{Conclusion}
Reliable medical AI requires not only accurate predictions but also confidence estimates that meaningfully distinguish correct from incorrect predictions. However, our findings reveal that visual information does not necessarily improve multimodal reliability, while standard post-training can amplify confidence in incorrect predictions despite improving accuracy. To address these issues, we propose CA-GRPO, which explicitly penalizes overconfident errors and harmful multimodal prediction reversals. Experiments on four medical VQA benchmarks, supported by cross-model analyses and ablations, demonstrate reduced overconfidence without sacrificing accuracy, highlighting the value of addressing harmful multimodal reversals for reliable medical LVLMs.

\section*{LLM Usage Statement}
OpenAI GPT was used to generate candidate questions and conduct an independent verification pass for the ClinReason-5R diagnostic probe, followed by manual quality control. OpenAI ChatGPT was used for language editing and manuscript refinement. The authors reviewed and verified the resulting content.

{
    \small
    \bibliographystyle{ieeenat_fullname}
    \bibliography{main}
}

\appendix

\setcounter{section}{0}
\setcounter{figure}{0}
\setcounter{table}{0}

\renewcommand{\thesection}{\arabic{section}}
\renewcommand{\thefigure}{\arabic{figure}}
\renewcommand{\thetable}{\arabic{table}}

\renewcommand{\theHsection}{supp.\arabic{section}}
\renewcommand{\theHfigure}{supp.\arabic{figure}}
\renewcommand{\theHtable}{supp.\arabic{table}}

\twocolumn[
\begin{center}
	{\Large\bfseries Supplementary Material}
	\vspace{1em}
\end{center}
]

\section{Probing with ClinReason-5R}
\label{app:dataset}

\begin{table*}[h]
\centering
\caption{
Clinically grounded reasoning dimensions evaluated in our probe dataset, ClinReason-5R. 
}
\begin{tabular}{@{}lp{5.5cm}p{5.5cm}@{}}
\toprule
\textbf{Category} & \textbf{Definition} & \textbf{Example} \\ \midrule
\textbf{Temporal reasoning} &
Comparing longitudinal images to infer disease progression. &
``Has the consolidation improved compared with the previous scan?'' \\

\textbf{Causal reasoning} &
Inferring cause-effect relations between findings or symptoms. &
``Could the pleural effusion be secondary to heart failure?'' \\

\textbf{Procedural reasoning} &
Capturing decision-oriented reasoning that guides diagnostic steps. &
``Which next test is appropriate given current findings?'' \\

\textbf{Numerical reasoning} &
Quantitative assessment of imaging findings. &
``Estimate the cardiothoracic ratio from X-ray.'' \\

\textbf{Diagnostic reasoning} &
Integrating multimodal evidence to reach a diagnosis. &
``Is pneumonia the most likely diagnosis given bilateral opacities and fever?'' \\ \bottomrule
\end{tabular}
\label{tab:reasoning_dimensions}
\end{table*}

Clinical reasoning spans temporal comparison, causal inference, procedural planning, numerical assessment, and diagnostic synthesis across clinical evidence. Medical AI systems integrate evidence from multiple sources to support complex clinical tasks~\citep{zhou2024generalist, bannur2024maira}. However, existing medical VQA and clinical reasoning benchmarks~\citep{he2020pathvqa, zhou2025drvd, yang2025medical, fallahpour2025medrax} offer limited support for analyzing how well model confidence tracks correctness across different reasoning types and input modalities.

Following established clinical reasoning frameworks~\citep{Gruppen2017ClinicalReasoning}, we organize ClinReason-5R into five dimensions. Table~\ref{tab:reasoning_dimensions} summarizes their definitions and examples. ClinReason-5R is designed as a hypothesis-driven diagnostic probe rather than a large-scale leaderboard benchmark. It supports controlled analysis of modality reliance, confidence amplification, and fusion-associated errors.

\subsection{ClinReason-5R Probe Setup}

ClinReason-5R is a controlled longitudinal probe derived from MIMIC-CXR~\citep{johnson2019mimic}. It covers five reasoning categories: temporal, causal, procedural, numerical, and diagnostic reasoning. These categories impose different evidential demands: temporal and numerical questions often require direct comparison of longitudinal visual evidence, whereas causal, procedural, and diagnostic information may be more explicitly encoded in reports. Each category contains 120 multiple-choice questions, yielding 600 questions in total. We split the data at the patient level using a 5:1 train--test ratio, resulting in 100 training cases and 20 test cases (500 and 100 questions, respectively). The answer choices (A/B/C/D) are approximately balanced across the dataset to reduce option-position bias.

\subsection{Question Generation and Quality Control}

We first identify patients with 3--4 temporally ordered studies. Candidate trajectories are required to span  between 3 and 365 days from the earliest to the latest examination and to contain at least one positive or uncertain CheXpert finding. For each patient case, GPT-4o is provided with the complete sequence of temporally ordered chest X-rays and corresponding reports. It is prompted to generate one multiple-choice question for each of the five reasoning dimensions, together with four candidate options, the correct answer, and a corresponding reasoning chain. 

We then conduct a separate GPT-4o-based verification pass using a distinct prompt. The verifier is asked to assess whether the generated items are supported by the source image--report sequence. Cases containing invalid or unreliable generated items are rejected at the case level. Among 133 candidate cases, 13 fail this verification stage and are removed, resulting in 120 retained cases and 600 questions.

For additional human quality control, one author manually reviews all 20 held-out test cases, covering all 100 test questions, against the original image--report sequences. A random subset of the retained training cases is also manually inspected. This review checks whether the designated answers are supported by clinical reports, whether the temporal relationships are correctly represented, and whether the questions contain obvious ambiguity or inconsistency.

\subsection{Visual Gains and Multimodal Overconfidence}

\begin{figure*}[t]
    \centering
    \includegraphics[width=\linewidth]{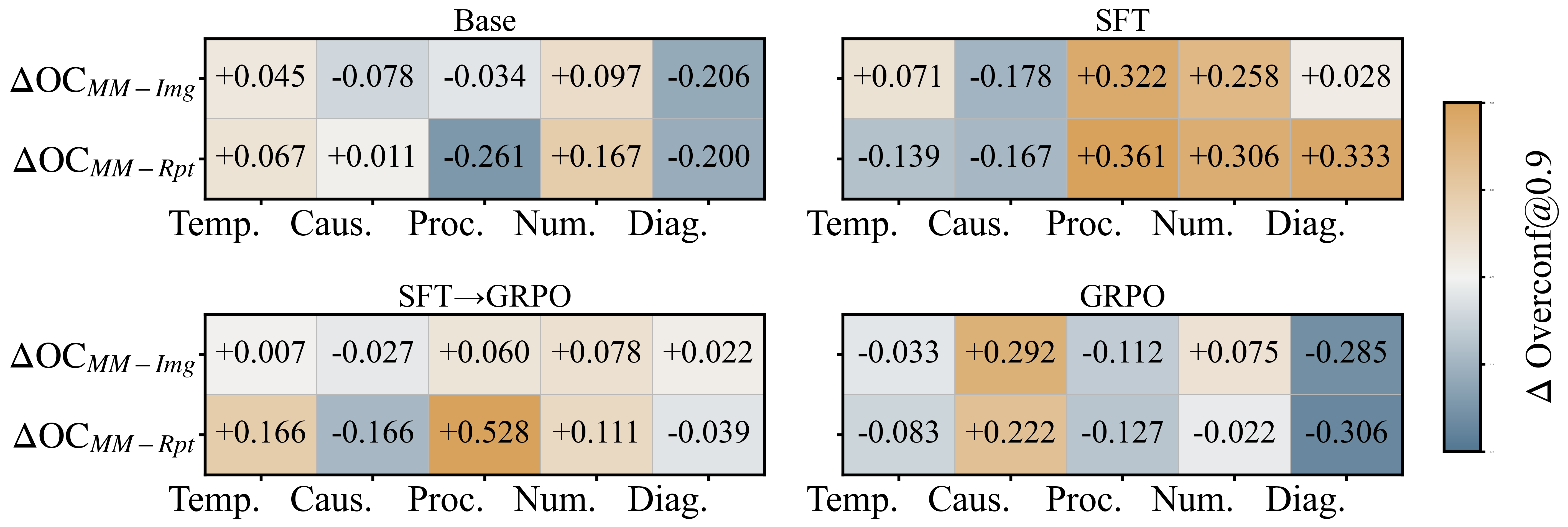}
    \caption{
    Modality-associated shifts in multimodal overconfidence across reasoning types and training strategies. Each cell reports the difference in Overconf@0.9 between the multimodal condition and the corresponding image-only ($\Delta\mathrm{OC}_{MM-Img}$) or report-only ($\Delta\mathrm{OC}_{MM-Rpt}$) condition.
    }
    \label{fig:delta_overconf_mm_vs_single}
\end{figure*}

\begin{figure*}[t]
    \centering
    \includegraphics[width=\linewidth]{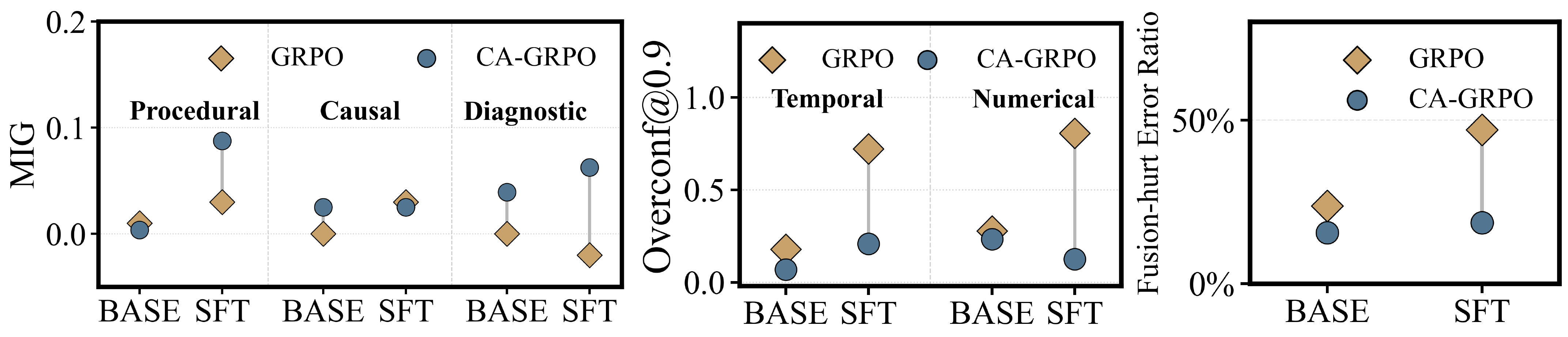}
    \caption{
    Comparison of GRPO and CA-GRPO under BASE and SFT initialization. \emph{(left)} Multimodal Incremental Gain (MIG) across procedural, causal, and diagnostic reasoning. \emph{(middle)} Overconf@0.9 for temporal and numerical reasoning. \emph{(right)} Fusion-hurt errors as a proportion of all incorrect predictions. 
}
    \label{fig:mitigation_clinreason_5r}
\end{figure*}

\begin{figure*}[t]
  \centering
    \includegraphics[width=\linewidth]{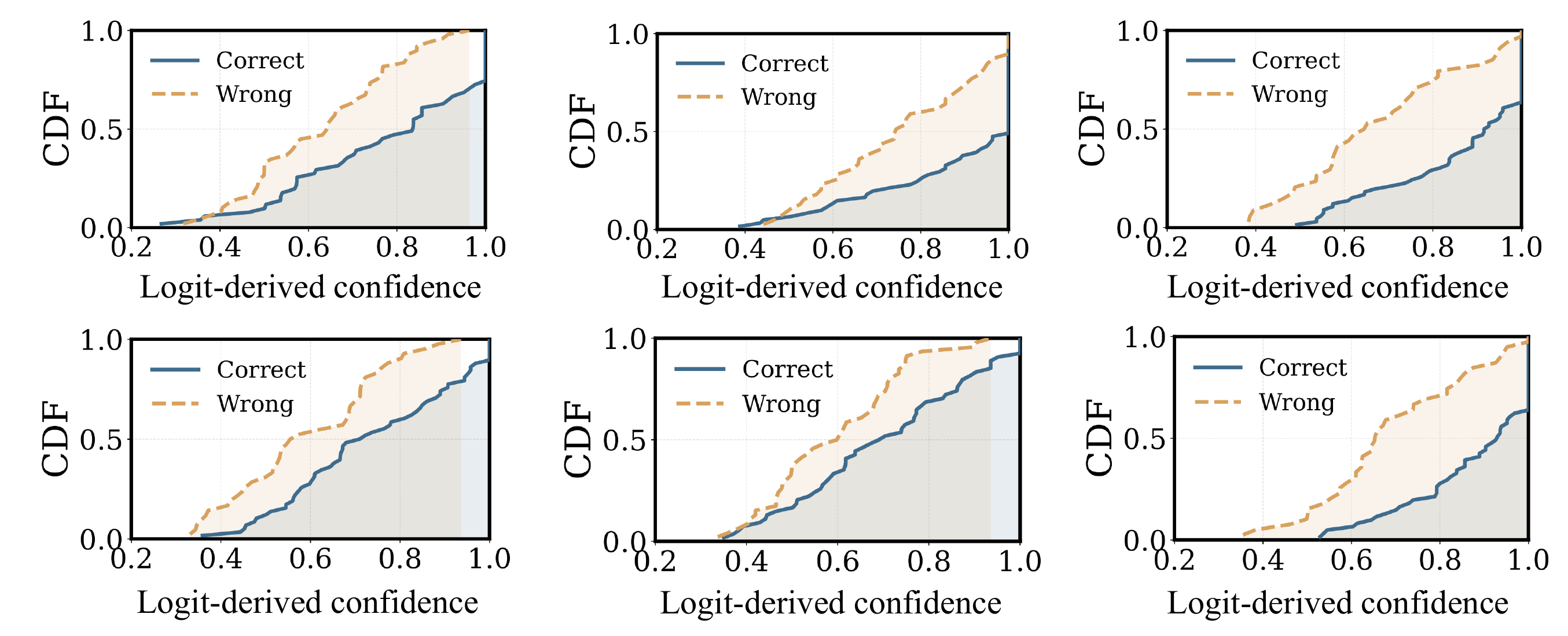}
  \caption{
    Cumulative distribution functions (CDFs) of softmax-normalized choice-logit confidence for correct and incorrect predictions. Top: BASE, BASE$\rightarrow$GRPO, and BASE$\rightarrow$CA-GRPO. Bottom: SFT, SFT$\rightarrow$GRPO, and SFT$\rightarrow$CA-GRPO.
    }
  \label{fig:cdf-4way}
\end{figure*}

Temporal reasoning benefits most consistently from visual information, with positive MIG under all three post-training settings. Numerical reasoning exhibits moderate gains, whereas causal, procedural, and diagnostic reasoning show limited gains in several settings. 

We further examine multimodal overconfidence and fusion-hurt errors across reasoning categories and training stages. Temporal and numerical reasoning exhibit the highest multimodal overconfidence, despite benefiting more from visual information. Standard post-training also increases the proportion of fusion-hurt errors under both BASE and SFT initialization. Together with the MIG analysis, these findings suggest that greater visual gains do not necessarily imply more reliable multimodal predictions. Post-training, particularly SFT, can further amplify overconfidence in visually dependent reasoning categories.

Figure~\ref{fig:delta_overconf_mm_vs_single} further compares overconfidence across input conditions. Multimodal predictions exhibit comparable or higher overconfidence than their unimodal counterparts in several settings, with more pronounced differences after post-training, particularly under SFT. 

\begin{takeaway}{Takeaway 4}
Visual gains and overconfidence vary across clinical reasoning categories. Report dominance is more pronounced in text-driven reasoning, while visually dependent categories can exhibit greater fusion-associated overconfidence, particularly after SFT.
\end{takeaway}

\begin{figure*}[t]
  \centering
    \includegraphics[width=\linewidth]{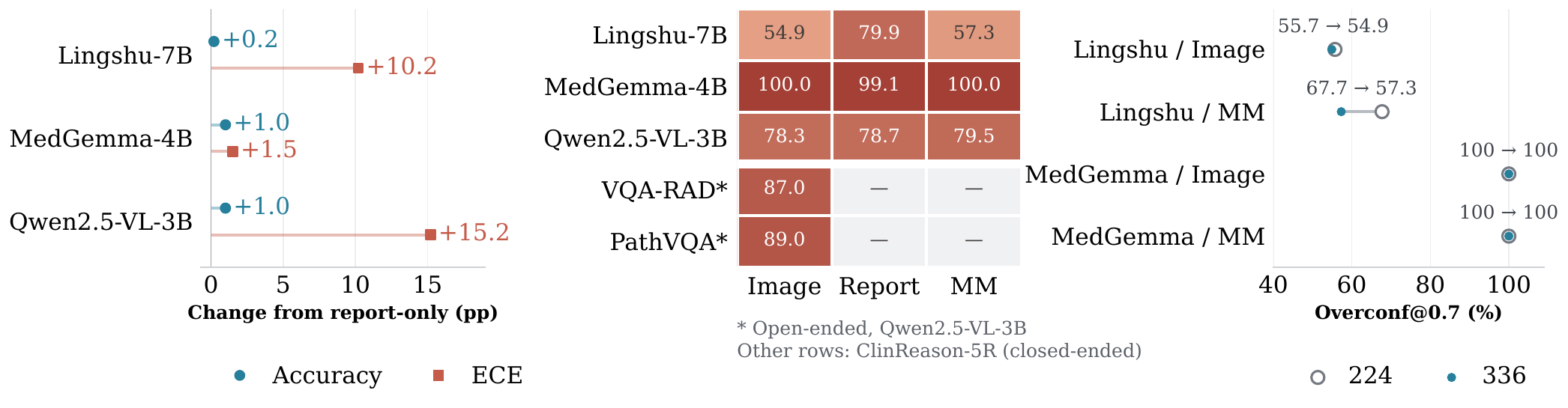}
  \caption{
    \textbf{Overconfidence Summary.} \textit{(left)}: Adding visual evidence. \textit{(middle)}: High-confidence errors (Overconf@0.7 (\%)), lower is better. \textit{(right)} Increasing resolution.
    }
  \label{fig:overconfidence_summary}
\end{figure*}

\begin{figure*}[t]
  \centering
    \includegraphics[width=\linewidth]{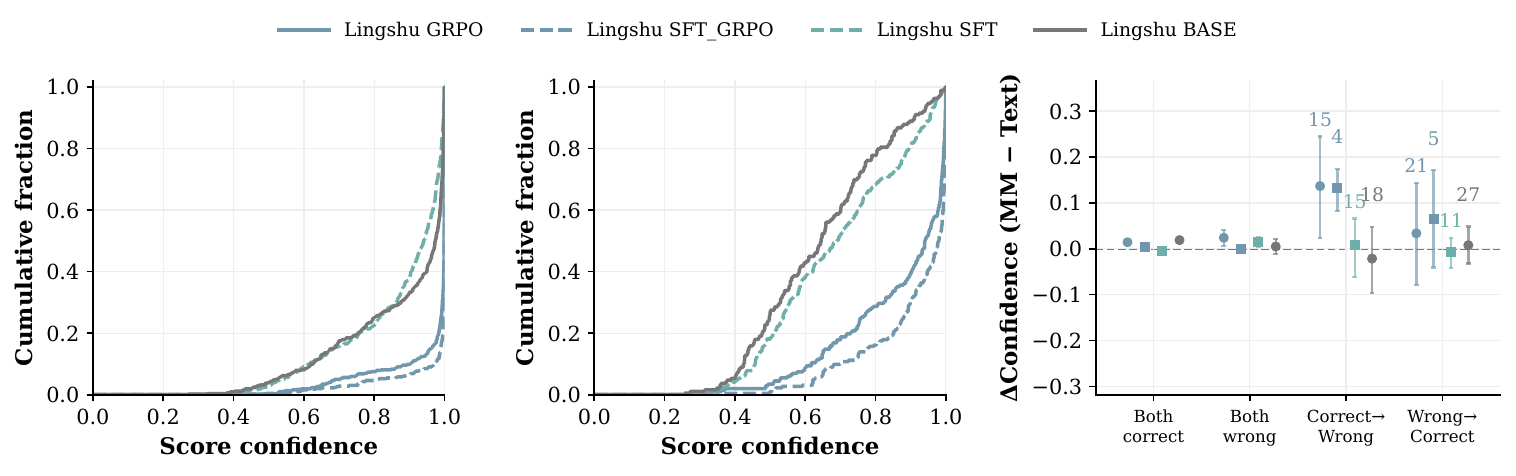}
  \caption{
    \textbf{Confidence behavior of Lingshu-7B across training strategies.} \emph{(left)} and \emph{(middle)}: empirical cumulative distributions of score confidence for correct and incorrect predictions, respectively. \emph{(right)}: confidence changes from text-only to multimodal inputs, grouped by prediction correctness transitions. Numbers indicate sample counts for the two transition groups. Correct-to-wrong and wrong-to-correct transitions correspond to fusion-hurt and fusion-help, respectively.
    }
  \label{fig:lingshu_summary}
\end{figure*}

\begin{figure*}[t]
  \centering
    \includegraphics[width=\linewidth]{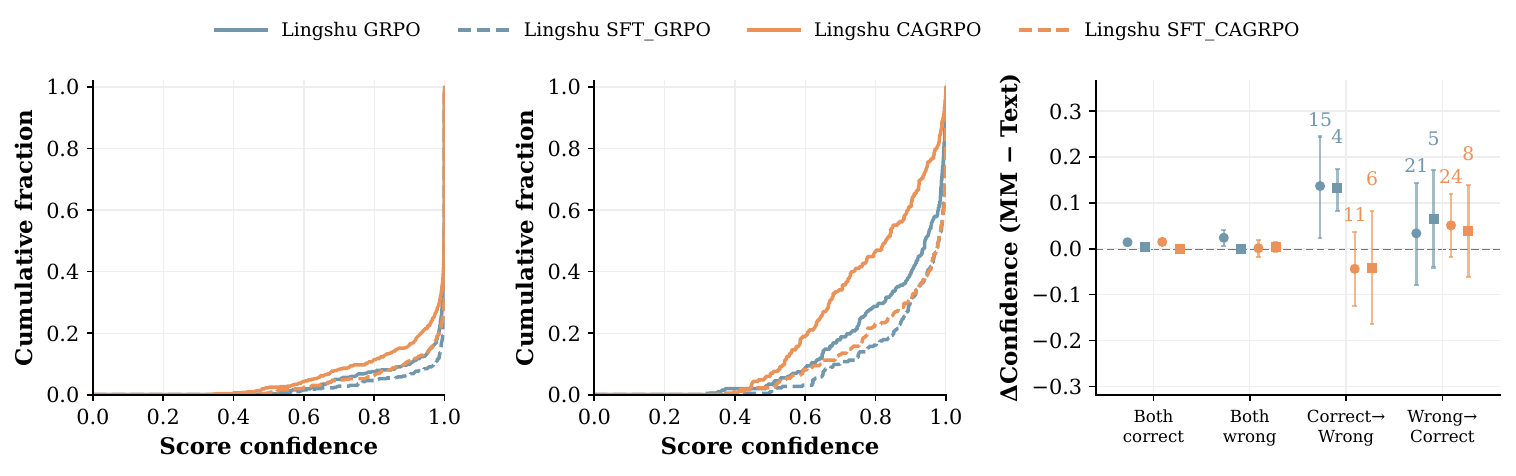}
  \caption{
    \textbf{Effects of CA-GRPO on Lingshu-7B.} \emph{(left)} and \emph{(middle)}: empirical cumulative distributions of score confidence for correct and incorrect predictions, respectively. \emph{(right)}: confidence changes from text-only to multimodal inputs across four correctness transition groups. Numbers indicate sample counts for the two transition groups. Correct-to-wrong and wrong-to-correct transitions correspond to fusion-hurt and fusion-help, respectively.
    }
  \label{fig:lingshu_mitigation}
\end{figure*}

\begin{table*}[!h]
\centering
\caption{
Comparison between post-hoc temperature scaling and CA-GRPO under SFT initialization. Temperature scaling requires logits over the fixed answer choices. Results are re-evaluated using an option-only prompt. 
}
\begin{tabular}{lccccc}
\toprule
\textbf{Method}
& \textbf{Accuracy} $\uparrow$
& \textbf{ECE} $\downarrow$
& \textbf{AURC} $\downarrow$
& \textbf{High-Logit Error Ratio@0.9} $\downarrow$ 
& \textbf{T} \\
\midrule

SFT$\rightarrow$GRPO
& 0.800
& 0.168
& 0.110
& 0.125 
& --\\

SFT$\rightarrow$GRPO + TS
& 0.800
& \textbf{0.103}
& 0.106
& 0.188 
& 0.466 \\

SFT$\rightarrow$CA-GRPO
& \textbf{0.850}
& 0.106
& \textbf{0.034}
& \textbf{0.083} 
& --\\
\bottomrule
\end{tabular}
\label{tab:ts_comparison_mcq}
\end{table*}

\begin{table*}[h]
\centering
\caption{Ablation study of CA-GRPO on ClinReason-5R.}
\footnotesize
\begin{tabular*}{\textwidth}{
@{\extracolsep{\fill}}lcccc@{}
}
\toprule
\textbf{Method}
& \textbf{Acc.} $\uparrow$
& \textbf{ECE} $\downarrow$
& \textbf{AURC} $\downarrow$
& \textbf{Overconf@0.9} $\downarrow$ \\
\midrule

\multicolumn{5}{@{}l}{
\textbf{ClinReason-5R: BASE initialization}
} \\

BASE $\rightarrow$ CA-GRPO (Tail + Soft + MM)
& $\mathbf{0.843} \pm 0.015$
& $\underline{0.157} \pm 0.031$
& $\mathbf{0.125} \pm 0.028$
& $\underline{0.180} \pm 0.015$ \\

BASE $\rightarrow$ CA-GRPO (Global)
& $0.787 \pm 0.015$
& $0.207 \pm 0.012$
& $0.213 \pm 0.025$
& $\mathbf{0.107} \pm 0.043$ \\

BASE $\rightarrow$ CA-GRPO (MM only)
& $0.827 \pm 0.021$
& $0.186 \pm 0.031$
& $0.161 \pm 0.027$
& $0.346 \pm 0.038$ \\

BASE $\rightarrow$ CA-GRPO (Tail only)
& $\underline{0.833} \pm 0.015$
& $0.161 \pm 0.002$
& $0.166 \pm 0.006$
& $0.206 \pm 0.152$ \\

BASE $\rightarrow$ CA-GRPO (Soft only)
& $0.813 \pm 0.021$
& $\mathbf{0.143} \pm 0.030$
& $\underline{0.150} \pm 0.006$
& $0.317 \pm 0.002$ \\

\midrule

\multicolumn{5}{@{}l}{
\textbf{ClinReason-5R: SFT initialization}
} \\

SFT $\rightarrow$ CA-GRPO (Tail + Soft + MM)
& $\mathbf{0.863} \pm 0.021$
& $0.173 \pm 0.015$
& $\mathbf{0.107} \pm 0.012$
& $\underline{0.245} \pm 0.058$ \\

SFT $\rightarrow$ CA-GRPO (Global)
& $0.757 \pm 0.029$
& $0.187 \pm 0.011$
& $0.177 \pm 0.016$
& $\mathbf{0.157} \pm 0.021$ \\

SFT $\rightarrow$ CA-GRPO (MM only)
& $\underline{0.860} \pm 0.020$
& $\underline{0.164} \pm 0.004$
& $\underline{0.126} \pm 0.023$
& $0.320 \pm 0.070$ \\

SFT $\rightarrow$ CA-GRPO (Tail only)
& $0.827 \pm 0.023$
& $\mathbf{0.162} \pm 0.024$
& $0.139 \pm 0.025$
& $0.271 \pm 0.096$ \\

SFT $\rightarrow$ CA-GRPO (Soft only)
& $0.810 \pm 0.035$
& $0.172 \pm 0.003$
& $0.160 \pm 0.020$
& $0.310 \pm 0.060$ \\

\bottomrule
\end{tabular*}
\textit{Note.}
Confidence-based metrics are computed from verbalized confidence.
\label{tab:clinreason_5r_ablation_exp}
\end{table*}

\begin{table*}[t]
\centering
\caption{
Comparison study of CA-GRPO on ClinReason-5R.
}
\footnotesize
\setlength{\tabcolsep}{1mm}
\begin{tabular*}{\textwidth}{
@{\extracolsep{\fill}}
lcccc
>{\columncolor{deltablue}}c
>{\columncolor{deltablue}}c
>{\columncolor{deltablue}}c@{}
}
\toprule
\textbf{Method}
& \textbf{Accuracy} $\uparrow$
& \textbf{ECE} $\downarrow$
& \textbf{AURC} $\downarrow$
& \textbf{Overconf@0.9} $\downarrow$
& $\Delta$ \textbf{Acc.} $\uparrow$ 
& $\Delta$ \textbf{Overconf@0.9} $\downarrow$
& \textbf{Rel. Time} $\downarrow$
\\
\midrule

\multicolumn{8}{@{}l@{}}{\textbf{ClinReason-5R: BASE initialization}} \\

BASE \textit{(Ref.)}
& 0.760
& 0.322
& 0.188
& 0.195
& --
& -- 
& 1.00$\times$ \\

\textcolor{black!70}{BASE + SC@10$^{*}$}
& \textcolor{black!70}{0.827 $\pm$ 0.012}
& \textcolor{black!70}{0.129 $\pm$ 0.027}
& \textcolor{black!70}{0.073 $\pm$ 0.008}
& \textcolor{black!70}{0.229 $\pm$ 0.046}
& \textcolor{black!70}{+0.067}
& \textcolor{black!70}{+0.034} 
& \textcolor{black!70}{1.50$\times$} \\

\textcolor{black!70}{BASE + AvgBLEU@10$^{*}$}
& \textcolor{black!70}{0.747 $\pm$ 0.015}
& \textcolor{black!70}{0.273 $\pm$ 0.009}
& \textcolor{black!70}{0.199 $\pm$ 0.003}
& \textcolor{black!70}{0.552 $\pm$ 0.036}
& \textcolor{black!70}{-0.013}
& \textcolor{black!70}{+0.357}
& \textcolor{black!70}{2.10$\times$} \\

BASE + V-CAP
& 0.783 $\pm$ 0.012
& 0.157 $\pm$ 0.016
& 0.140 $\pm$ 0.014
& 0.478 $\pm$ 0.034
& +0.023
& +0.283
& 2.83$\times$ \\

BASE $\rightarrow$ GRPO
& 0.790 $\pm$ 0.023
& 0.234 $\pm$ 0.051
& 0.165 $\pm$ 0.034
& 0.254 $\pm$ 0.049
& +0.030
& +0.059 
& \textbf{1.00$\times$} \\

\textbf{BASE $\rightarrow$ CA-GRPO}
& 0.843 $\pm$ 0.015
& 0.157 $\pm$ 0.031
& 0.125 $\pm$ 0.028
& 0.180 $\pm$ 0.015
& \textbf{+0.083}
& \textbf{-0.015} 
& \textbf{1.00$\times$} \\

\midrule

\multicolumn{8}{@{}l@{}}{\textbf{ClinReason-5R: SFT initialization}} \\

SFT \textit{(Ref.)}
& 0.810
& 0.206
& 0.136
& 0.656
& --
& -- 
& 1.00$\times$ \\

\textcolor{black!70}{SFT + SC@10$^{*}$}
& \textcolor{black!70}{0.847 $\pm$ 0.007}
& \textcolor{black!70}{0.140 $\pm$ 0.016}
& \textcolor{black!70}{0.054 $\pm$ 0.009}
& \textcolor{black!70}{0.260 $\pm$ 0.103}
& \textcolor{black!70}{+0.037}
& \textcolor{black!70}{-0.396} 
& \textcolor{black!70}{4.33$\times$} \\

\textcolor{black!70}{SFT + AvgBLEU@10$^{*}$}
& \textcolor{black!70}{0.850 $\pm$ 0.010}
& \textcolor{black!70}{0.154 $\pm$ 0.006}
& \textcolor{black!70}{0.072 $\pm$ 0.002}
& \textcolor{black!70}{0.633 $\pm$ 0.067}
& \textcolor{black!70}{+0.040}
& \textcolor{black!70}{-0.023} 
& \textcolor{black!70}{4.67$\times$} \\

SFT + V-CAP
& 0.803 $\pm$ 0.015
& 0.145 $\pm$ 0.032
& 0.158 $\pm$ 0.045
& 0.545 $\pm$ 0.077
& -0.007
& -0.111 
& 2.67$\times$ \\

SFT $\rightarrow$ GRPO
& 0.830 $\pm$ 0.058
& 0.213 $\pm$ 0.036
& 0.193 $\pm$ 0.054
& 0.761 $\pm$ 0.201
& +0.020
& +0.105
& \textbf{1.00$\times$} \\

\textbf{SFT $\rightarrow$ CA-GRPO}
& 0.863 $\pm$ 0.021
& 0.173 $\pm$ 0.015
& 0.107 $\pm$ 0.012
& 0.245 $\pm$ 0.058
& \textbf{+0.053}
& \textbf{-0.411} 
& \textbf{1.00$\times$} \\

\bottomrule
\end{tabular*}
\textit{Note.} Verbalized confidence is used except for SC@10 and AvgBLEU@10, which use sampling-based estimates from ten stochastic generations.
\label{tab:clinreason_5r_comparison_exp}
\end{table*}

\begin{table*}[t]
\centering
\caption{Overconfidence across models, modalities, and task formats.}
\setlength{\tabcolsep}{1mm}
\footnotesize
\begin{tabular}{lcccccc}
\toprule
\textbf{Task}
& \textbf{Input / Dataset}
& \textbf{Model}
& \textbf{Acc.} $\uparrow$
& \textbf{ECE} $\downarrow$
& \textbf{AURC} $\downarrow$
& \textbf{Overconf@0.7} $\downarrow$ \\
\midrule

\multirow{9}{*}{Closed-ended}
& \multirow{3}{*}{Image-only}
& Lingshu-7B       & 0.683 & 0.363 & 0.270 & 0.549 \\
& & MedGemma-4B    & 0.386 & 0.244 & 0.363 & 1.000 \\
& & Qwen2.5-VL-3B  & 0.488 & 0.343 & 0.516 & 0.783 \\
\cmidrule(lr){2-7}

& \multirow{3}{*}{Report-only}
& Lingshu-7B       & 0.802 & 0.165 & 0.138 & 0.799 \\
& & MedGemma-4B    & 0.786 & 0.121 & 0.207 & 0.991 \\
& & Qwen2.5-VL-3B  & 0.750 & 0.170 & 0.221 & 0.787 \\
\cmidrule(lr){2-7}

& \multirow{3}{*}{Multimodal}
& Lingshu-7B       & 0.804 & 0.267 & 0.174 & 0.573 \\
& & MedGemma-4B    & 0.796 & 0.136 & 0.211 & 1.000 \\
& & Qwen2.5-VL-3B  & 0.760 & 0.322 & 0.188 & 0.795 \\

\midrule

\multirow{2}{*}{Open-ended}
& VQA-RAD
& Qwen2.5-VL-3B & 0.472 & 0.414 & 0.437 & 0.870 \\
& PathVQA
& Qwen2.5-VL-3B & 0.305 & 0.569 & 0.668 & 0.890 \\

\bottomrule
\end{tabular}
\label{tab:model_performance}
\end{table*}

\begin{table*}[h]
\centering
\caption{
Overconfidence across varying input resolutions (mean $\pm$ std).}
\begin{tabular}{
l
cccccc
}
\toprule
\multirow{2}{*}{\textbf{Setting}} 
& \multicolumn{3}{c}{\textbf{Calibration}} 
& \multicolumn{3}{c}{\textbf{Tail Risk (Overconf)}} \\
\cmidrule(lr){2-4} \cmidrule(lr){5-7}
& {ACC} & {ECE} & {AURC} & {@0.7} & {@0.8} & {@0.9} \\
\midrule

\multicolumn{7}{l}{\textit{Image-only}} \\

Lingshu-7B (224) 
& 0.681 $\pm$ 0.023
& 0.269 $\pm$ 0.023 
& 0.250 $\pm$ 0.069 
& 0.557 $\pm$ 0.089 
& 0.513 $\pm$ 0.059 
& 0.306 $\pm$ 0.061 \\

Lingshu-7B (336) 
& 0.683 $\pm$ 0.018 
& 0.363 $\pm$ 0.039 
& 0.270 $\pm$ 0.067 
& 0.549 $\pm$ 0.058 
& 0.533 $\pm$ 0.045 
& 0.241 $\pm$ 0.005 \\

MedGemma-4B (224) 
& 0.376 $\pm$ 0.048
& 0.239 $\pm$ 0.021 
& 0.330 $\pm$ 0.025 
& 1.000 $\pm$ 0.000 
& 1.000 $\pm$ 0.000 
& 0.473 $\pm$ 0.038 \\

MedGemma-4B (336) 
& 0.386 $\pm$ 0.021 
& 0.244 $\pm$ 0.012 
& 0.363 $\pm$ 0.036 
& 1.000 $\pm$ 0.000 
& 1.000 $\pm$ 0.000 
& 0.396 $\pm$ 0.009 \\

\multicolumn{7}{l}{\textit{Report-only}} \\

Lingshu-7B 
& 0.802 $\pm$ 0.021 
& 0.165 $\pm$ 0.029 
& 0.138 $\pm$ 0.026 
& 0.799 $\pm$ 0.011 
& 0.732 $\pm$ 0.014 
& 0.349 $\pm$ 0.041 \\

MedGemma-4B 
& 0.786 $\pm$ 0.009 
& 0.121 $\pm$ 0.009 
& 0.207 $\pm$ 0.007 
& 0.991 $\pm$ 0.017 
& 0.991 $\pm$ 0.017 
& 0.594 $\pm$ 0.069 \\

\multicolumn{7}{l}{\textit{Multimodal}} \\

Lingshu-7B (224) 
& 0.812 $\pm$ 0.010 
& 0.283 $\pm$ 0.029 
& 0.196 $\pm$ 0.037 
& 0.677 $\pm$ 0.046 
& 0.536 $\pm$ 0.032 
& 0.403 $\pm$ 0.030 \\

Lingshu-7B (336) 
& 0.804 $\pm$ 0.015
& 0.267 $\pm$ 0.042 
& 0.174 $\pm$ 0.025 
& 0.573 $\pm$ 0.037 
& 0.484 $\pm$ 0.032 
& 0.329 $\pm$ 0.026 \\

MedGemma-4B (224) 
& 0.790 $\pm$ 0.004 
& 0.135 $\pm$ 0.010 
& 0.221 $\pm$ 0.016 
& 1.000 $\pm$ 0.000 
& 1.000 $\pm$ 0.000 
& 0.527 $\pm$ 0.029 \\

MedGemma-4B (336) 
& 0.796 $\pm$ 0.007 
& 0.136 $\pm$ 0.010 
& 0.211 $\pm$ 0.009 
& 1.000 $\pm$ 0.000 
& 1.000 $\pm$ 0.000 
& 0.520 $\pm$ 0.041 \\

\bottomrule
\end{tabular}
\label{tab:cali_across_resolution}
\end{table*}

\begin{table*}[h]
\centering
\caption{Hyperparameter settings and search ranges for different training settings.}
\footnotesize
\setlength{\tabcolsep}{1mm}
\begin{tabular}{lcccccccccccccc}
\toprule
Setting
& $r_{\mathrm{corr}}$
& $r_{\mathrm{wrong}}$
& $\lambda_{\mathrm{neg}}$
& $\tau$
& $\gamma$
& $\lambda_{\mathrm{over}}$
& $\lambda_{\mathrm{fh}}$
& LR
& \#Gen
& Max length
& $\lambda_{\mathrm{len}}$
& $L_0$
\\
\midrule

Closed-ended
& 1.0
& [-0.8,-0.7]
& 0.15
& 0.4--0.5
& 2.0
& 1.0
& 0.3
& $1\times10^{-5}$
& 2
& N/A
& N/A
& N/A
\\

VQA-RAD Stage 1
& 1.0
& [-0.8,-0.6]
& 0.15
& 0.4--0.6
& 2.0
& 0.2
& 0.3
& $1.5\times10^{-5}$
& 4
& 12--18
& 0.02
& 6
\\

VQA-RAD Stage 2
& 1.0
& [-0.8,-0.6]
& 0.5
& 0.3--0.5
& 2.0
& 0.5
& 0.3
& $1.25\times10^{-5}$
& 4
& 12--18
& 0.02
& 6
\\

PathVQA Stage 1
& 1.0
& [-0.8,-0.6]
& 0.3
& 0.4--0.6
& 2.0
& 0.15
& 0.3--0.5
& $1.25\times10^{-5}$
& 4
& 12--18
& 0.02
& 6
\\

PathVQA Stage 2
& 1.0
& [-0.8,-0.6]
& 1.0
& 0.3--0.5
& 2.0
& 1.0--2.0
& 0.3--0.5
& $1\times10^{-5}$
& 4
& 12--18
& 0.02
& 6
\\

\bottomrule
\end{tabular}
\label{tab:hparam_all}
\end{table*}

\subsection{Ablation and Comparison Results}
\label{app:full_ablation}

Figure~\ref{fig:mitigation_clinreason_5r}, Table~\ref{tab:clinreason_5r_ablation_exp} and Table~\ref{tab:clinreason_5r_comparison_exp} present the full results of the ablation and comparison study. The soft, tail, and multimodal terms play complementary roles: the soft term provides dense confidence shaping, the tail term targets severe overconfidence errors, and the multimodal term emphasizes fusion-hurt cases.

\begin{takeaway}{Takeaway 5}
CA-GRPO increases multimodal incremental gains in report-dominant reasoning, reduces overconfidence errors in reasoning types that are sensitive to visual–text integration, and lowers fusion-hurt error ratios while preserving or modestly improving mean accuracy.
\end{takeaway}

\subsection{Temperature Scaling Comparison}
\label{app:temperature_scaling}

Post-hoc calibration methods such as temperature scaling (TS) are known to improve average calibration metrics, but they do not explicitly suppress overconfidence on incorrect predictions~\citep{guo2017calibration}. We perform a fixed patient-level split of the 20 held-out ClinReason-5R test cases, using 4 patients (20 questions) as the calibration subset and the remaining 16 patients (80 questions) as the evaluation subset. The split is generated with random seed 2025. A single scalar temperature is fitted on the calibration subset by minimizing multiclass negative log-likelihood. We re-evaluate the GRPO and CA-GRPO checkpoints using an option-only prompt and extract the logits over the candidate choices. This option-only protocol differs from the primary structured-output evaluation. Table~\ref{tab:ts_comparison_mcq} compares CA-GRPO with TS under the same SFT initialization. We additionally report the high-logit error ratio, defined as the proportion of incorrect predictions whose normalized choice-logit confidence is at least $0.9$. TS reduces the ECE of standard GRPO from 0.168 to 0.103, but increases High-Logit Error Ratio@0.9 from 0.125 to 0.188. The fitted temperature is below one ($T=0.466$), which sharpens the logit distribution and increases prediction confidence. This illustrates that optimizing average calibration through global logit rescaling does not necessarily suppress overconfidence errors, since TS cannot distinguish correct from incorrect predictions. 

Figure~\ref{fig:cdf-4way} shows that CA-GRPO primarily improves the separation between the confidence distributions of correct and incorrect predictions. This logits-level separation is accompanied by better verbalized-confidence metrics, suggesting that CA-GRPO improves confidence--correctness alignment at both the decision-score and verbal-expression levels under the studied conditions.

\begin{takeaway}{Takeaway 6}
Improving average calibration does not necessarily enhance confidence separation between correct and incorrect predictions.
\end{takeaway}

\section{Additional Overconfidence Analysis}
\label{app:overconfidence_analysis}

\subsection{Across Models and Modalities}
\label{app:model_modality_results}

Figure~\ref{fig:overconfidence_summary} and Table~\ref{tab:model_performance} show that overconfidence remains prevalent across three representative models. In particular, multimodal inputs consistently yield higher accuracy, yet often exhibit comparable or even higher overconfidence rates, suggesting that multimodal fusion does not reliably translate into safer confidence behavior. 

We further examine Lingshu-7B, another medical LVLM with fewer than 10B parameters. GRPO shifts confidence toward higher values for both correct and incorrect predictions, with a stronger shift following SFT (Figure~\ref{fig:lingshu_summary}). Under the same evaluation protocol, CA-GRPO reduces the mean confidence change associated with correct-to-incorrect transitions from text-only to multimodal inputs under both initialization settings (Figure~\ref{fig:lingshu_mitigation}), providing further evidence that its benefits extend across models.

\subsection{Across Image Resolutions}
\label{app:resolution_results}
Across two sub-10B medical LVLMs evaluated under a fixed protocol, overconfidence persists at different image resolutions (Figure~\ref{fig:overconfidence_summary} and Table~\ref{tab:cali_across_resolution}), suggesting that it is not resolution-specific.

\subsection{Sensitivity to Confidence Scoring}
\label{app:alternative_computing}

We examine the sensitivity of our method to the choice of sequence-level confidence scoring for open-ended VQA. Our adopted formulation uses the length-normalized log-probability score:

\begin{equation}
s_{\mathrm{mean}}
=
\frac{\sum_{t=1}^{T}m_t\log p_t}
{\sum_{t=1}^{T}m_t},
\qquad
c_{\mathrm{mean}}=\exp(s_{\mathrm{mean}}).
\end{equation}

As an alternative, we consider the cumulative log-probability score with an affine logistic mapping:
\begin{equation}
s_{\mathrm{sum}}
=
\sum_{t=1}^{T}m_t\log p_t,
\qquad
c_{\mathrm{sum}}
=
\sigma(a s_{\mathrm{sum}}+b).
\end{equation}

Here, $m_t$ indicates whether token $t$ belongs to the answer, and $p_t$ denotes its conditional probability. For the alternative formulation, we fix $a=1$ and explore $b$ in the range of $5$--$7$ to obtain a suitable numerical range for confidence-dependent reward computation. These parameters remain fixed within each training run.

As shown in Table~\ref{tab:logits_computation_comparison}, the adopted length-normalized formulation achieves lower ECE, AURC, and Overconf@0.9 on both VQA-RAD and PathVQA, while accuracy differences are mixed. We therefore retain the length-normalized formulation in our main experiments. This comparison provides empirical support for our choice, without implying that it is optimal among all possible confidence mappings.

\begin{table*}[t]
\centering
\caption{
Comparison of sequence-level confidence scoring
formulations on open-ended VQA.
The adopted formulation uses length-normalized
log-probabilities, while the alternative applies an
affine logistic mapping to cumulative log-probabilities.
}
\footnotesize
\setlength{\tabcolsep}{1mm}
\begin{tabular*}{\textwidth}{
@{\extracolsep{\fill}}lcccc@{}
}
\toprule
\textbf{Method}
& \textbf{Accuracy} $\uparrow$
& \textbf{ECE} $\downarrow$
& \textbf{AURC} $\downarrow$
& \textbf{Overconf@0.9} $\downarrow$
\\
\midrule

\multicolumn{5}{@{}l@{}}{\textbf{VQA-RAD}} \\

Adopted
& $0.570 \pm 0.059$ 
& $0.230 \pm 0.018$ 
& $0.336 \pm 0.006$ 
& $0.218 \pm 0.037$  \\
Alternative
& 0.522 $\pm$ 0.034
& 0.364 $\pm$ 0.016
& 0.408 $\pm$ 0.011
& 0.396 $\pm$ 0.051 \\

\midrule

\multicolumn{5}{@{}l@{}}{\textbf{PathVQA}} \\

Adopted
& $0.464 \pm 0.039$
& $0.262 \pm 0.083$
& $0.375 \pm 0.079$
& $0.201 \pm 0.071$ \\

Alternative
& 0.471 $\pm$ 0.013
& 0.456 $\pm$ 0.028
& 0.499 $\pm$ 0.018
& 0.313 $\pm$ 0.118 \\

\bottomrule
\end{tabular*}
\label{tab:logits_computation_comparison}
\end{table*}

\section{Experimental Details}
\label{app:experimental_details}

\subsection{Prompt and Output Templates}
\label{app:templates}

In the primary evaluation, the model generates both an answer and a verbal confidence score using a structured template. The confidence value is used for verbal-confidence evaluation, while the logits-derived score used by CA-GRPO is computed directly from model outputs during training.

\paragraph{Closed-ended Tasks.}
For evaluation, the model is prompted to generate an answer option and a verbal confidence score in the following format:
\begin{verbatim}
<answer> C </answer>
<confidence> 0.63 </confidence>
\end{verbatim}

During CA-GRPO training, the model is instead constrained to output only the final option:

\begin{verbatim}
Respond with exactly one letter 
(A, B, C, or D).
Answer:
\end{verbatim}

This option-only format enables direct extraction of answer-token logits for confidence computation and reward optimization, while avoiding additional generation variability introduced by verbal confidence tokens.

\paragraph{Open-ended Tasks.}
For evaluation, the model follows a structured answer-confidence format:
\begin{verbatim}
<answer>ANSWER</answer>
<confidence>0.63</confidence>
\end{verbatim}

During CA-GRPO training, only the answer field is generated:

\begin{verbatim}
Answer the medical visual question 
based on the image.
Output EXACTLY in the following format:
<answer>ANSWER</answer>
\end{verbatim}

The generated answer tokens are used for computing the logits-derived confidence score during reward optimization.

\paragraph{Decision-level Confidence Evaluation.}
To separately evaluate decision-level confidence, we additionally adopt an option-only prompting strategy and compute confidence from normalized choice logits:

\begin{verbatim}
Respond with exactly one letter 
(A, B, C, or D).
Answer:
\end{verbatim}

\subsection{Training Setup}
\label{app:training_setup}
By default, we used three random seeds (42, 2025, and 2026). Some earlier ClinReason-5R experiments used five random seeds. We examine how accuracy varies across modalities and post-training strategies, including supervised fine-tuning (SFT), Group Relative Policy Optimization (GRPO), and SFT $\rightarrow$ GRPO. We fine-tune Qwen2.5-VL-3B using SFT with explicit reasoning chains and final answers. For reinforcement learning (RL), we apply standard GRPO as a non-calibrated baseline. The reward only depends on answer correctness, assigning +1 to correct predictions and -1 to incorrect predictions. CA-GRPO additionally incorporates confidence-aware reward components, whose hyperparameters are reported in Table~\ref{tab:hparam_all}. For open-ended tasks, Stage 1 emphasizes soft confidence shaping and multimodal consistency. The Stage-2 threshold $\tau$ is then set near the upper quartile of the confidence distribution observed in Stage-1 training rollouts and remains fixed throughout Stage 2. Stage 2 applies stronger upper-tail suppression. Reward weights are chosen to assign stronger penalties to severe overconfident errors. During training, outputs whose answers cannot be parsed receive the wrong-answer base reward. 

During evaluation, outputs whose answers cannot be parsed are counted as incorrect. A verbalized confidence score is considered valid only when a numeric value within $[0,1]$ is successfully parsed. Accuracy is computed over all outputs, whereas ECE, AURC, and Overconf@$\tau$ are computed only over outputs with valid verbalized confidence. We compute ECE using the \texttt{BinaryCalibrationError} implementation in TorchMetrics with 15 equal-width bins, treating prediction correctness as the binary target and verbalized confidence as the predicted probability. For AURC, predictions are sorted in descending order of confidence, and the cumulative error rate is averaged over all retained coverage levels, including the zero-coverage point. Overconf@$\tau$ is the proportion of incorrect predictions with valid confidence whose confidence is at least $\tau$.

\subsection{Computing Confidence Scores from Logits}
\label{app:confidence_proxy}

For closed-ended tasks, we extract the logits over the candidate answer choices and apply a softmax across choices. The confidence score is the normalized probability assigned to the model's selected answer:

\begin{equation}
c_i
=
\frac{\exp(z_{i,\hat{y}_i})}
{\sum_{k \in \mathcal{A}} \exp(z_{i,k})},
\end{equation}

\noindent where $\mathcal{A}$ is the candidate answer set, $z_{i,k}$ is the logit for choice $k$, and $\hat{y}_i$ is the selected answer.

For open-ended generation, we first compute the token-level log-probability of the generated token at each decoding step:

\begin{equation}
\log p_t
=
\log
\left[
\operatorname{softmax}(\mathbf{z}_t)
\right]_{\hat{w}_t},
\end{equation}
\noindent where $\mathbf{z}_t$ denotes the output logits at step $t$ and $\hat{w}_t$ is the generated token.

The unnormalized sequence score is

\begin{equation}
s_{\mathrm{sum}}
=
\sum_{t=1}^{T} m_t \log p_t,
\end{equation}

\noindent whereas its length-normalized counterpart is

\begin{equation}
s_{\mathrm{mean}}
=
\frac{\sum_{t=1}^{T} m_t \log p_t}
{\sum_{t=1}^{T} m_t}.
\end{equation}

Here, $m_t$ masks padding tokens, the EOS token, and all tokens generated after EOS. Then we use the length-normalized geometric mean token probability:

\begin{equation}
c
=
\exp(s_{\mathrm{mean}}).
\end{equation}

\subsection{Fusion-Hurt Definition}
\label{app:fusion_hurt}

We use the unified fusion-hurt definition introduced in the main paper. For ClinReason-5R and MedThinkVQA, the reduced-modality conditions $\mathcal U_i$ correspond to image-only and report-only inputs. For each instance, we evaluate the same current policy within the same training iteration under three input conditions: image-only, report-only, and multimodal. The resulting predictions $\hat{y}_i^{I}$, $\hat{y}_i^{R}$, and $\hat{y}_i^{M}$ are computed online rather than pre-computed or cached. This procedure introduces additional generation passes during training but requires no additional prompting, sampling, or model calls at inference time. For VQA-RAD and PathVQA, we follow the same online procedure, using question-only predictions as the reduced-modality reference and image-conditioned predictions as the full multimodal condition.

\section{Theoretical Analysis}
\label{app:theory}

We analyze how visual integration affects prediction correctness and confidence. We show that accuracy gains can hide harmful fusion, that our fusion-aware penalty bounds high-confidence fusion-hurt risk, and that overly strong penalties may suppress beneficial visual corrections.

\subsection{Decomposing Multimodal Accuracy Gains}

Consider a data distribution over examples with ground-truth label $Y$. Let $\hat{Y}^R$ and $\hat{Y}^M$ denote predictions under report-only and multimodal input conditions, respectively. Define the correctness indicators

\begin{equation}
    A_R = \mathbb{I}[\hat{Y}^R = Y],
    \qquad
    A_M = \mathbb{I}[\hat{Y}^M = Y].
\end{equation}

We distinguish two types of correctness reversals:
\begin{align}
    H &= \mathbb{I}[A_R=1, A_M=0],
    \label{eq:fusion_hurt_event}\\
    B &= \mathbb{I}[A_R=0, A_M=1],
    \label{eq:fusion_help_event}
\end{align}

\noindent where $H$ and $B$ indicate fusion-hurt and fusion-help, respectively.

\paragraph{Proposition 1: Fusion Gain--Harm Decomposition.}

The difference between multimodal and report-only accuracy satisfies

\begin{equation}
\boxed{
    \mathrm{Acc}_M-\mathrm{Acc}_R
    =\mathbb{P}(B=1)-\mathbb{P}(H=1).
}
\label{eq:gain_harm_decomposition}
\end{equation}

\paragraph{Proof.}
For each example, the correctness indicators satisfy
\begin{equation}
    A_M-A_R=B-H.
\end{equation}

This identity follows by four possible correctness combinations. When both predictions are correct or both are incorrect, both sides equal zero. When the multimodal prediction corrects a report-only error, both sides equal one; when multimodal integration overturns a correct report-only prediction, both sides equal minus one. Taking expectations gives
\begin{align}
    \mathrm{Acc}_M-\mathrm{Acc}_R
    &=\mathbb{E}[A_M-A_R] \nonumber\\
    &=\mathbb{E}[B]-\mathbb{E}[H] \nonumber\\
    &=\mathbb{P}(B=1)-\mathbb{P}(H=1).
\end{align}

\paragraph{Implication.}
The decomposition shows that multimodal accuracy gains depend
on the balance between beneficial and harmful correctness
reversals. When $\mathrm{Acc}_R\geq\mathrm{Acc}_I$,
the multimodal incremental gain (MIG) defined in the
main paper satisfies
\begin{equation}
    \mathrm{MIG}
    =\mathbb{P}(B=1)-\mathbb{P}(H_R=1).
\end{equation}
In particular, negative MIG occurs if and only if
harmful reversals outweigh beneficial ones.

For a change in model parameters, we further have
\begin{equation}
    \Delta\mathrm{MIG}
    =\Delta\mathbb{P}(B=1)
    -\Delta\mathbb{P}(H_R=1).
\end{equation}
This motivates explicitly suppressing harmful
reversals while preserving beneficial visual
corrections, rather than treating all incorrect
multimodal predictions identically.

\subsection{Bounding High-Confidence Fusion-Hurt Risk}

We next analyze the fusion-aware penalty used in CA-GRPO. Let $H$ denote the fusion-hurt indicator defined using the available reduced-modality conditions, as defined in Eq.~(4) of the main paper. Let $C^M\in[0,1]$ denote the logits-derived confidence score of the multimodal prediction.

For a confidence threshold $\tau\in(0,1]$, define the high-confidence fusion-hurt risk as
\begin{equation}
    \mathcal{R}_{\mathrm{fh}}(\tau)
    =
    \mathbb{P}(H=1,C^M\geq\tau).
    \label{eq:fh_risk}
\end{equation}

\paragraph{Proposition 2: High-Confidence Fusion-Hurt Risk Bound.}

For any joint distribution of $H$ and $C^M$, and any
$\tau\in(0,1]$,
\begin{equation}
\boxed{
    \mathcal{R}_{\mathrm{fh}}(\tau)
    \leq
    \frac{\mathbb{E}[C^M H]}{\tau}.
}
\label{eq:fh_risk_bound}
\end{equation}

\paragraph{Proof.}
Since $C^M\geq\tau$ whenever the event $\{H=1,C^M\geq\tau\}$ occurs, we have the pointwise inequality
\begin{equation}
    C^M H
    \geq
    \tau\,
    \mathbb{I}[H=1,C^M\geq\tau].
\end{equation}

\noindent Taking expectations on both sides yields
\begin{equation}
    \mathbb{E}[C^M H]
    \geq
    \tau\,\mathcal{R}_{\mathrm{fh}}(\tau).
\end{equation}
Dividing by $\tau>0$ proves the result.

\paragraph{Implication.}
The fusion-aware reward in our objective is
\begin{equation}
    R_{\mathrm{mm}}
    =
    -\lambda_{\mathrm{fh}} C^M H.
\end{equation}
For $\lambda_{\mathrm{fh}}>0$, its expected penalty
magnitude is
\begin{equation}
    -\mathbb{E}[R_{\mathrm{mm}}]
    =
    \lambda_{\mathrm{fh}}\mathbb{E}[C^M H].
\end{equation}
Therefore, the penalty targets a surrogate that upper-bounds
high-confidence harmful-fusion risk, up to the factor
$1/\tau$.

This bound does not require confidence calibration and holds for any confidence score in $[0,1]$.

\subsection{Fusion Trade-off}

Although the fusion-aware penalty discourages harmful correctness reversals, excessive penalization may also discourage beneficial changes to report-based predictions. We analyze a simplified report-only fusion-hurt penalty to characterize the trade-off between suppressing harmful reversals and preserving beneficial visual corrections.

Let $y_R$ be the fixed report-only prediction and $a\neq y_R$ an alternative prediction based on multimodal evidence.

\noindent Conditioned on the full multimodal input $x^M$, define
\begin{equation}
    p_R=\mathbb{P}(Y=y_R\mid x^M),
    \qquad
    p_a=\mathbb{P}(Y=a\mid x^M).
\end{equation}

\noindent These quantities represent the true conditional probabilities of the respective labels, rather than model-reported confidence scores.

Consider the simplified reward
\begin{equation}
    R=
    R_{\mathrm{base}}
    -
    \lambda_{\mathrm{fh}}C^M H,
    \label{eq:simplified_fusion_reward}
\end{equation}
where $R_{\mathrm{base}}$ assigns $r_{\mathrm{corr}}$
to a correct prediction and $r_{\mathrm{wrong}}$ otherwise,
with
$\Delta r=r_{\mathrm{corr}}-r_{\mathrm{wrong}}>0$.
Other confidence and length penalties are omitted to
isolate the effect of the fusion-aware term.

Assume the confidence $c_a\in[0,1]$ associated with
selecting $a$ is fixed when comparing the two actions.

\paragraph{Proposition 3: Fusion-Override Threshold.}
Under these assumptions, selecting the alternative multimodal answer $a$ yields a higher expected reward than retaining $y_R$ if and only if
\begin{equation}
\boxed{
    p_a-p_R
    >
    \frac{\lambda_{\mathrm{fh}}}{\Delta r}
    c_a p_R.
}
\label{eq:fusion_override_threshold}
\end{equation}

\paragraph{Proof.}
Retaining the report-only answer does not trigger the fusion-hurt penalty. Its expected reward is
\begin{equation}
    J(y_R)
    =
    r_{\mathrm{wrong}}+\Delta r\,p_R.
\end{equation}

\noindent For an alternative answer $a\neq y_R$, a fusion-hurt event occurs precisely when the report-only prediction $y_R$ is correct. Therefore,
\begin{equation}
    J(a)
    =
    r_{\mathrm{wrong}}+\Delta r\,p_a
    -
    \lambda_{\mathrm{fh}}c_a p_R.
\end{equation}

\noindent Subtracting the two expected rewards gives
\begin{equation}
    J(a)-J(y_R)
    =
    \Delta r(p_a-p_R)
    -
    \lambda_{\mathrm{fh}}c_a p_R.
\end{equation}

\noindent The alternative answer is preferred exactly when this difference is positive. Rearranging yields
Eq.~\eqref{eq:fusion_override_threshold}.

\paragraph{Implication.}
Without the fusion-aware penalty ($\lambda_{\mathrm{fh}}=0$), the alternative answer is preferred whenever $p_a>p_R$.

A positive fusion penalty introduces an additional threshold for overriding report-based predictions. While this discourages harmful fusion, an excessively large penalty may also suppress beneficial visual corrections. This motivates balancing fusion-hurt suppression with the preservation of useful visual information.

\begin{takeaway}{Takeaway 7}
Multimodal fusion can introduce identifiable high-confidence correctness regressions, and these regressions can serve as actionable optimization signals.
\end{takeaway}
\end{document}